\documentclass[10pt,twocolumn,letterpaper]{article}

\usepackage[pagenumbers]{cvpr} 

\definecolor{cvprblue}{rgb}{0.21,0.49,0.74}
\usepackage[pagebackref,breaklinks,colorlinks,allcolors=cvprblue]{hyperref}

\usepackage{array}
\usepackage{booktabs}
\usepackage[table]{xcolor}
\usepackage{adjustbox}
\usepackage{amsmath,amsfonts}
\usepackage{algorithmic}
\usepackage{algorithm}
\usepackage{textcomp}
\usepackage{stfloats}
\usepackage{url}
\usepackage{verbatim}
\usepackage{graphicx}
\usepackage{multirow}
\usepackage{hyperref}
\usepackage{xcolor}
\usepackage{colortbl}
\usepackage{amssymb}
\usepackage{subcaption}
\usepackage{makecell}
\usepackage[numbers]{natbib}

\def\confName{CVPR}
\def\confYear{2027}

\title{MOTSR: Learning Multi-Order Temporal Dynamics with Spatial Residuals for Generalizable AI-Generated Video Detection}

\author{
	Hang Wang$^{1,2}$ \qquad Chao Shen$^{1}$\\
	$^{1}$Xi'an Jiaotong University\\
	$^{2}$The Hong Kong Polytechnic University\\
	{\tt\small cshangwang@xjtu.edu.cn, chaoshen@xjtu.edu.cn}
}

\begin{document}
\maketitle

\begin{abstract}
Recent advances in video generation have made AI-generated videos increasingly realistic, posing significant challenges to reliable authenticity verification. 
Although temporal dynamics provide valuable forensic cues, summarizing them with predefined statistics may discard discriminative structure in frame-level feature trajectories. 
Furthermore, temporal modeling alone may overlook spatial characteristics relevant to video authenticity.
To address these limitations, we propose MOTSR, a dual-branch framework that learns multi-order temporal dynamics with spatial residuals for generalizable AI-generated video detection.
Specifically, we derive first- and second-order differences from pretrained visual features and jointly encode them with the original frame representations to capture multi-order temporal patterns. 
In parallel, a lightweight convolutional branch learns fine-grained forensic representations from high-pass spatial residuals.
Both branches are jointly optimized using fused and auxiliary classification objectives, while their video-level logits are averaged for final prediction. 
Extensive experiments on five benchmarks covering 46 generators demonstrate that MOTSR achieves a mean AP of 98.34\%, AUC of 98.38\%, and ACC of 89.73\%, consistently outperforming 18 representative baselines. 
Code and pretrained models will be released at \url{https://github.com/hwang-cs-ime/MOTSR}
\end{abstract}    
\section{Introduction}
\label{sec:introduction}

Recent video generation models, such as Sora 2~\cite{Sora2},
Veo 3.1~\cite{Veo31}, Kling 3.0~\cite{Kling3}, and
Seedance 2.5~\cite{Seedance25}, have enabled increasingly
realistic and temporally coherent video synthesis
conditioned on text prompts and visual references.
These advances have expanded creative possibilities in filmmaking, advertising, and digital media production while reducing the cost of video creation.
However, the growing accessibility of synthetic videos also facilitates fabricated visual events, deceptive narratives, and the spread of misinformation~\cite{chesney2019deep, vaccari2020deepfakes}.
As synthetic videos become increasingly difficult to distinguish from authentic recordings, reliable and generalizable AI-generated video detection is essential for safeguarding media authenticity and public trust~\cite{verdoliva2020media, anonymous2026rift}.

Existing AI-generated video detection methods investigate spatial artifacts and temporal inconsistencies. AIGVDet~\cite{bai2024ai} and DeMamba~\cite{chen2024demamba} combine spatial and temporal cues, while DeCoF~\cite{Ma2024DetectingAV} focuses on inter-frame consistency. D3~\cite{Zheng_2025_ICCV} and ReStraV~\cite{interno2025aigenerated} characterize temporal variations through second-order features and trajectory geometry, whereas TSC-Net~\cite{shang2026temporal} learns frequency-aware temporal representations. Meanwhile, SpecSem-Net~\cite{wei2026specsem} and RIFT~\cite{anonymous2026rift} explore high-frequency and noise residuals for video forensics. 
Despite these advances, statistical summaries of temporal feature trajectories may obscure discriminative feature-wise temporal variations, while such summaries do not explicitly characterize local high-frequency residual patterns within individual frames. 
These limitations motivate jointly learning multi-order temporal dynamics and spatial residual representations.

To this end, we propose MOTSR, a dual-branch framework that learns multi-order temporal dynamics with spatial residuals for generalizable AI-generated video detection. Specifically, the temporal branch integrates pretrained visual features with their first- and second-order differences, employing a Transformer encoder to capture temporal dependencies across the sampled frames. In parallel, the spatial branch extracts high-pass residuals through local mean subtraction and employs a lightweight convolutional encoder to learn fine-grained spatial representations. 
The two branches are jointly optimized using both joint and branch-specific classification objectives, and their video-level logits are fused for final prediction.

Our main contributions are summarized as follows:
\begin{itemize}
    \item We propose MOTSR, a dual-branch framework that jointly models multi-order temporal dynamics and fine-grained spatial residual patterns for generalizable AI-generated video detection.

    \item We develop a multi-order temporal learning strategy that combines frame embeddings with first- and second-order feature differences to capture discriminative temporal dependencies. In parallel, a lightweight spatial branch learns fine-grained residual representations through convolutional encoding and video-level aggregation.

    \item We evaluate MOTSR on five benchmarks covering 46 generator subsets, achieving a mean AP of 98.34\%, AUC of 98.38\%, and ACC of 89.73\%. Extensive ablation studies further validate the effectiveness of multi-order temporal modeling and spatial residual representations.
\end{itemize}

\section{Related Work}
\label{sec:related_work}

\subsection{DeepFake Video Detection}
DeepFake video detection has primarily focused on manipulated facial content by exploiting spatial artifacts and temporal inconsistencies. STIL~\cite{10.1145/3474085.3475508} introduces spatial and temporal inconsistency modules to capture forgery artifacts across consecutive frames. FTCN~\cite{zheng2021exploring} emphasizes temporal coherence through fully temporal convolutions and a Temporal Transformer. MRE-Net~\cite{pang2023mre} employs multi-rate sampling and excitation modules to capture short- and long-term spatiotemporal inconsistencies. ISTVT~\cite{zhao2023istvt} utilizes decomposed spatiotemporal attention and a self-subtraction mechanism to identify spatial and temporal forgery artifacts. Similarly, DIP~\cite{nie2024dip} explores directional motion inconsistencies through attention and inconsistency diffusion.

Other studies investigate more effective temporal representations and improved generalization. TALL~\cite{xu2023tall} rearranges consecutive video frames into a thumbnail layout to preserve spatiotemporal dependencies with reduced computational overhead. MINTIME~\cite{10547206} introduces identity-aware attention and temporal positional embeddings to handle videos containing multiple faces of varying sizes. Style Latent Flows~\cite{choi2024exploiting} analyzes temporal variations in facial style latent representations using a recurrent network and style attention to improve cross-manipulation generalization.

Beyond visual artifacts, audio-visual approaches exploit inconsistencies between facial motion and accompanying audio. Audio-Visual Anomaly Detection~\cite{feng2023self} models the distribution of audio-visual synchronization features using authentic videos and identifies manipulated content through anomalous likelihoods. AVFF~\cite{oorloff2024avff} learns cross-modal correspondences through self-supervised representation learning and audio-visual feature fusion. Although these methods establish the effectiveness of temporal and multimodal forensic cues, their primary detection settings differ from identifying fully AI-generated videos across diverse scenes and generation mechanisms.

\subsection{AI-Generated Video Detection}

Existing AI-generated video detection methods investigate spatial artifacts and temporal inconsistencies to distinguish synthetic videos from authentic recordings. AIGVDet~\cite{bai2024ai} employs a dual-branch CNN to capture anomalies in RGB frames and optical flow, followed by decision-level fusion. DeMamba~\cite{chen2024demamba} introduces a detail-oriented Mamba module to model spatial and temporal inconsistencies, together with the large-scale GenVideo benchmark. In contrast, DeCoF~\cite{Ma2024DetectingAV} focuses on inter-frame consistency while reducing reliance on generator-specific spatial artifacts.

Another line of research investigates temporal characteristics of real and AI-generated videos. Over-coherence detection~\cite{brokman2026training} exploits abnormal temporal coherence in pretrained video representations without requiring detector training. D3~\cite{Zheng_2025_ICCV} introduces second-order temporal differences of frame-level feature distances and measures their variability for training-free detection. ReStraV~\cite{interno2025aigenerated} analyzes the geometry of visual feature trajectories using stepwise distances and curvature statistics. Beyond representation-based temporal analysis, NSG-VD~\cite{zhang2025NSGVD} introduces physics-driven normalized spatiotemporal gradients derived from probability flow conservation, while STALL~\cite{hayun2026stall} combines spatial and temporal likelihoods within a training-free detection framework.

Recent approaches further explore localized temporal patterns and fine-grained forensic artifacts. TSC-Net~\cite{shang2026temporal} constructs frequency-aware temporal slices, incorporates first- and second-order differences, and employs a lightweight Transformer to capture slice-level dependencies. SpecSem-Net~\cite{wei2026specsem} extracts high-frequency residuals through Fourier-based filtering and integrates them with semantic representations using gated fusion. RIFT~\cite{anonymous2026rift} combines geometric analysis of visual feature trajectories with steganalytic residual modeling to identify cross-scale coupling mismatches. 
In contrast, MOTSR learns multi-order temporal dynamics directly from pretrained frame-level features while incorporating independently encoded spatial residual representations.

\section{Motivation and Preliminary Analysis}
\label{sec:motivation}

\subsection{Multi-Order Temporal Variations}

\begin{figure}[htbp]
  \centering
  \includegraphics[width=\linewidth]{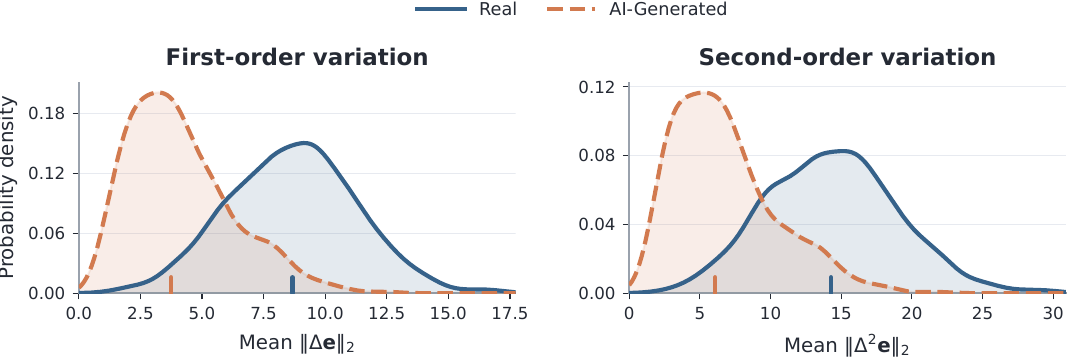}
  \caption{Multi-order temporal dynamics of real and AI-generated videos. Probability density distributions of first-order (left) and second-order (right) feature variations, estimated from 1,840 videos uniformly sampled across 46 generator subsets from five benchmarks. AI-generated videos generally exhibit smaller temporal variations.}
  \label{fig:fig1-a}
\end{figure}

To examine the discriminative characteristics of temporal dynamics in AI-generated videos, we analyze first- and second-order variations in a pretrained visual feature space.

Specifically, we sample 20 AI-generated videos from each of the 46 generator subsets spanning five benchmarks, together with 920 real videos from the GenVideo real test split, yielding 1,840 videos in total.
For each video, we uniformly sample $T=8$ frames and extract frame-level embeddings $\{\mathbf{e}_t\}_{t=1}^{T}$ using a frozen CLIP ViT-L/14 encoder.
The first- and second-order feature differences are defined as follows:
\begin{equation}
\begin{aligned}
\Delta\mathbf{e}_t &= \mathbf{e}_{t+1}-\mathbf{e}_t,\\
\Delta^2\mathbf{e}_t &= \Delta\mathbf{e}_{t+1}-\Delta\mathbf{e}_t,
\end{aligned}
\label{eq:temporal_differences}
\end{equation}
where the first-order differences measure successive feature transitions, and the second-order differences characterize changes in these transitions.
For each video, we average the $\ell_2$ norms of the valid difference vectors across temporal positions, yielding $\mathrm{Mean}\,\|\Delta\mathbf{e}\|_2$ and $\mathrm{Mean}\,\|\Delta^2\mathbf{e}\|_2$.
Fig.~\ref{fig:fig1-a} presents the kernel density estimates of these two statistics for real and AI-generated videos.

As illustrated in Fig.~\ref{fig:fig1-a}, AI-generated videos generally exhibit smaller first- and second-order feature variations than real videos, revealing differences in their temporal feature trajectories.
However, the overlapping distributions indicate that these global statistics do not consistently distinguish individual real and AI-generated videos.
More importantly, collapsing each difference sequence into a single scalar discards feature-wise variations and their temporal structure.
This motivates MOTSR to preserve the full multi-order difference vectors and learn discriminative temporal representations beyond predefined scalar statistics.

\subsection{Spatial Residuals Beyond Temporal Dynamics}

\begin{figure}[htbp]
  \centering
  \includegraphics[width=\linewidth]{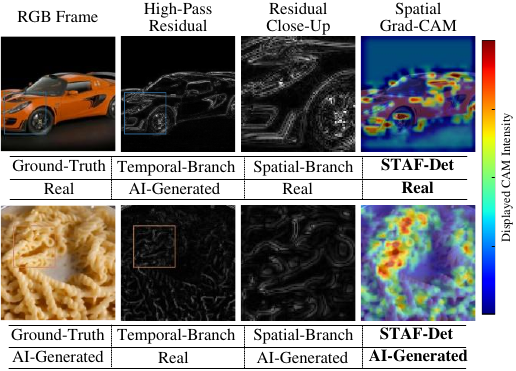}
  \caption{Spatial evidence beyond temporal dynamics. Representative real (top) and AI-generated (bottom) videos misclassified by the temporal branch but correctly classified by the spatial branch and the final MOTSR model.
  Each example shows an RGB frame, its high-pass residual, a zoomed-in residual crop, and the spatial Grad-CAM visualization. 
  }
  \label{fig:spatial_evidence}
\end{figure}

Temporal dynamics have demonstrated considerable effectiveness in AI-generated video detection, yet inter-frame feature differences do not explicitly characterize fine-grained residual patterns within individual frames~\cite{Zheng_2025_ICCV}.
Despite variations in spatial artifacts across generators, high-pass residuals provide an alternative representation for identifying local irregularities beyond frame-level temporal dynamics.
To assess the contribution of spatial residuals, we examine cases where the temporal branch produces incorrect predictions while both the spatial branch and MOTSR classify the videos correctly.

Across five benchmarks, the proportions of samples misclassified by the temporal branch but correctly identified by both the spatial branch and MOTSR are 2.01\%, 1.54\%, 2.07\%, 1.79\%, and 3.15\% for GenVideo, EvalCrafter, VideoPhy, VidProM, and GenVidBench, respectively.
These proportions are averaged equally across generator subsets within each benchmark, yielding a five-benchmark macro-average of 2.11\%.

Fig.~\ref{fig:spatial_evidence} illustrates two representative correction cases involving real and AI-generated videos.
The high-pass residual maps reveal fine-scale intensity variations, while the spatial Grad-CAM visualizations highlight regions associated with the spatial branch's predictions.
These findings highlight the discriminative contribution of spatial residuals when temporal modeling alone is insufficient, motivating their integration into MOTSR.

\subsection{Spatial--Temporal Complementarity}

\begin{table}[h]
    \centering
    \caption{Preliminary comparison of spatial-only, temporal-only, and joint spatial--temporal modeling. Results are averaged across five AI-generated video detection benchmarks.}
    \label{tab:motivation}
    \footnotesize
    \begin{tabular*}{0.85\columnwidth}{l | c c c}
    \toprule
    \textbf{Variant}
    & \textbf{Mean AP}
    & \textbf{Mean AUC}
    & \textbf{Mean ACC} \\
    \midrule
    Temporal-only
    & 95.42\%
    & 95.62\%
    & 88.65\% \\
    Spatial-only
    & 95.82\%
    & 95.09\%
    & 79.11\% \\
    \midrule
    \textbf{MOTSR}
    & \textbf{98.34\%}
    & \textbf{98.38\%}
    & \textbf{89.73\%} \\
    \bottomrule
    \end{tabular*}
\end{table}

The preceding analyses reveal distinct discriminative characteristics of temporal dynamics and spatial residuals in AI-generated videos. While multi-order temporal variations characterize the evolution of frame-level visual features, fine-grained spatial residual patterns can provide additional discrimination when temporal modeling alone fails. These observations motivate integrating both representations to improve generalization across video generators.

Table~\ref{tab:motivation} compares spatial-only, temporal-only, and joint spatial--temporal modeling across five benchmarks. Temporal-only modeling achieves a mean AUC of 95.62\% and ACC of 88.65\%, exceeding spatial-only modeling by 0.53\% and 9.54\%, respectively. Conversely, spatial-only modeling yields a slightly higher AP of 95.82\%, compared with 95.42\% for temporal-only modeling. By combining both branches, MOTSR achieves 98.34\% AP, 98.38\% AUC, and 89.73\% ACC, surpassing temporal-only modeling by 2.92\%, 2.76\%, and 1.08\%, respectively.

These improvements suggest that spatial residuals capture discriminative patterns not fully represented by multi-order temporal dynamics, motivating their integration within the proposed dual-branch framework.

\begin{figure*}[htbp]
    \centering
    \includegraphics[width=\textwidth]{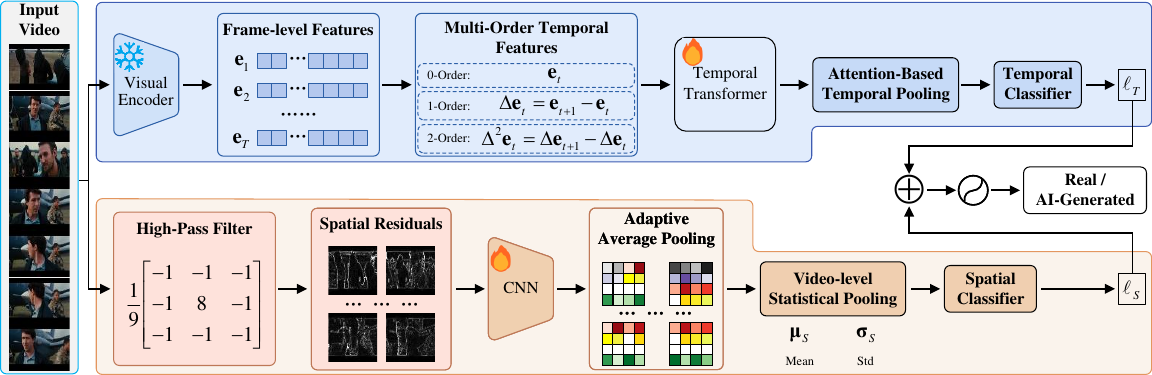}
    \caption{Overview of the proposed MOTSR framework. The temporal branch extracts frame-level features using a frozen visual encoder and integrates original representations with first- and second-order feature differences. A temporal Transformer and attention-based pooling capture temporal dependencies and produce video-level classification logits. In parallel, the spatial branch extracts high-pass residuals from individual frames and learns fine-grained spatial representations through a lightweight CNN, followed by spatial pooling and video-level statistical aggregation. Finally, the logits from both branches are fused to predict video authenticity.}
    \label{fig:framework}
\end{figure*}

\section{Methodology}
\label{sec:method}

Fig.~\ref{fig:framework} illustrates the overall framework of MOTSR, which jointly exploits multi-order temporal dynamics and spatial residual representations for generalizable AI-generated video detection.
Given an input video, we sample $T$ RGB frames and resize them to $H\times W$. The normalized frames are denoted by $\mathbf{X}=\{\mathbf{I}_t\}_{t=1}^{T}$, where $\mathbf{I}_t\in\mathbb{R}^{3\times H\times W}$.
The temporal branch constructs first- and second-order differences from frozen CLIP features and learns their joint representations through a Transformer encoder and attention-based pooling.
In parallel, the spatial branch extracts high-pass residuals via local mean subtraction and employs a lightweight convolutional encoder with spatial and temporal aggregation to capture fine-grained residual characteristics. 
The resulting video-level logits are fused for authenticity prediction, while the primary classification loss and auxiliary branch losses jointly optimize both branches.

\subsection{Multi-Order Temporal Dynamics Modeling}
\label{sec:temporal}

Temporal differences in pretrained feature space provide useful cues for distinguishing real videos from AI-generated ones. However, reducing temporal differences to fixed scalar statistics may discard discriminative information contained in their feature directions and temporal evolution. We therefore develop a learnable multi-order temporal branch that operates directly on frame-level feature vectors and their temporal differences.

\noindent\textbf{Temporal Difference Construction.}
Given each sampled frame $\mathbf{I}_t$, we employ a frozen CLIP visual encoder $\mathcal{E}$ to extract a $d_e$-dimensional feature embedding:
\begin{equation}
    \mathbf{e}_t=\mathcal{E}(\mathbf{I}_t),
    \quad t=1,\ldots,T,
\end{equation}
where $\mathbf{e}_t\in\mathbb{R}^{d_e}$.

Following Eq.~\eqref{eq:temporal_differences}, we derive first- and second-order differences from the frame embeddings to characterize temporal variations at different orders.
The first-order differences capture successive feature transitions, whereas the second-order differences characterize variations in these transitions over time.
Rather than reducing these dynamics to scalar statistics, MOTSR retains the full difference vectors, preserving feature-wise temporal variations for subsequent learnable projection and dependency modeling.
To maintain a consistent sequence length of $T$, we append one zero vector to the first-order sequence and two zero vectors to the second-order sequence.
Together with the original frame embeddings, these differences establish the multi-order feature sequences for subsequent temporal representation learning.

\noindent\textbf{Multi-Order Representation Learning.}
To integrate frame embeddings and their temporal differences, we employ order-specific normalization and learnable linear projections to map the three feature sequences into a shared $d$-dimensional representation space:
\begin{equation}
\begin{aligned}
\mathbf{z}_t^{(0)} &= \phi_0(\mathbf{e}_t),\\
\mathbf{z}_t^{(1)} &= \phi_1(\Delta\mathbf{e}_t),\\
\mathbf{z}_t^{(2)} &= \phi_2(\Delta^2\mathbf{e}_t),
\end{aligned}
\end{equation}
where each $\phi_k(\cdot)$ consists of layer normalization followed by a learnable linear projection.

The projected features are then integrated through an order-aware weighted combination:
\begin{equation}
\mathbf{z}_t =
\mathbf{z}_t^{(0)}
+\alpha\mathbf{z}_t^{(1)}
+\mathbf{z}_t^{(2)}
+\mathbf{p}_t,
\label{eq:multiorder_integration}
\end{equation}
where $\mathbf{p}_t$ is a learnable temporal positional embedding and $\alpha=\operatorname{Sigmoid}(a)$ is a scalar gating coefficient parameterized by a learnable variable $a$. This formulation adaptively regulates the contribution of first-order differences while preserving the original frame embeddings and second-order variations, yielding integrated multi-order representations for subsequent temporal dependency modeling.

\noindent\textbf{Temporal Dependency Modeling and Classification.}
To capture temporal dependencies across the integrated multi-order representations, we employ a Transformer encoder to model interactions among different temporal positions:
\begin{equation}
\mathbf{H}=\operatorname{Transformer}\left([\mathbf{z}_1,\ldots,\mathbf{z}_T]\right),
\end{equation}
where $\mathbf{H}=[\mathbf{h}_1,\ldots,\mathbf{h}_T]$ denotes the contextualized feature sequence, with $\mathbf{h}_t\in\mathbb{R}^{d}$.

Since the Transformer preserves the temporal sequence structure, we further employ attention-based temporal pooling to aggregate the contextualized features into a video-level representation:
\begin{equation}
\begin{aligned}
a_t &= \frac{\exp(\mathbf{w}_a^\top\mathbf{h}_t+b_a)}{\sum_{j=1}^{T}\exp(\mathbf{w}_a^\top\mathbf{h}_j+b_a)},\\
\mathbf{f}_T &= \operatorname{LN}\left(\sum_{t=1}^{T}a_t\mathbf{h}_t\right),
\end{aligned}
\label{eq:temporal_pooling}
\end{equation}
where $a_t$ denotes the normalized attention weight assigned to temporal position $t$, and $\mathbf{f}_T\in\mathbb{R}^{d}$ represents the aggregated video-level temporal embedding.

Finally, a linear classification head maps the video-level temporal representation to two class logits:
\begin{equation}
\boldsymbol{\ell}_T=\mathbf{W}_T\mathbf{f}_T+\mathbf{b}_T,
\quad \boldsymbol{\ell}_T\in\mathbb{R}^{2},
\end{equation}
which are subsequently combined with the spatial-branch logits for final authenticity prediction.

\subsection{Spatial Residual Modeling}
\label{sec:spatial}

While the temporal branch characterizes the evolution of frame-level embeddings, it does not explicitly capture fine-grained residual patterns within individual frames.
To complement temporal dynamics, we introduce a spatial branch that extracts local high-frequency variations and learns discriminative residual representations through lightweight convolutional encoding and video-level aggregation.

\noindent\textbf{High-Pass Residual Extraction.}
Given each normalized RGB frame $\mathbf{I}_t$, we extract high-pass residuals by subtracting its locally averaged counterpart:
\begin{equation}
\mathbf{R}_t =
\mathbf{I}_t -
\operatorname{AvgPool}_{3\times3}
\left(
\operatorname{Pad}_{\mathrm{ref}}(\mathbf{I}_t)
\right),
\label{eq:spatial_residual}
\end{equation}
where $\operatorname{Pad}_{\mathrm{ref}}$ denotes one-pixel reflection padding and $\operatorname{AvgPool}_{3\times3}$ performs channel-wise average pooling with a $3\times3$ kernel and unit stride.
This operation attenuates locally smooth responses while retaining high-frequency variations associated with fine-scale structures and intensity transitions.

The resulting residual maps are processed by a lightweight convolutional encoder:
\begin{equation}
\mathbf{F}_t = \mathcal{C}_S(\mathbf{R}_t),
\end{equation}
where $\mathcal{C}_S$ comprises a convolutional stem followed by three depthwise-separable convolutional blocks, with group normalization and GELU activations.
Through hierarchical convolutional encoding, the spatial branch transforms local residual responses into learned feature maps without requiring predefined artifact regions.

\noindent\textbf{Spatial and Video-Level Aggregation.}
Given the encoded feature map $\mathbf{F}_t$, we employ adaptive average pooling to obtain a fixed $4\times4$ spatial grid:
\begin{equation}
\mathbf{Q}_t =
\operatorname{AdaptiveAvgPool}_{4\times4}
(\mathbf{F}_t),
\label{eq:adaptive_pooling}
\end{equation}
where $\mathbf{Q}_t\in\mathbb{R}^{64\times4\times4}$ comprises $K=16$ local descriptors $\{\mathbf{q}_{t,k}\}_{k=1}^{K}$, with $\mathbf{q}_{t,k}\in\mathbb{R}^{64}$.

We aggregate these descriptors through uniform spatial averaging to construct a frame-level residual representation:
\begin{equation}
\mathbf{u}_t =
\frac{1}{K}\sum_{k=1}^{K}\mathbf{q}_{t,k}.
\label{eq:spatial_aggregation}
\end{equation}
This aggregation produces a compact spatial descriptor without introducing additional learnable patch-selection parameters.

To characterize the distribution of spatial residual responses across the sampled frames, we compute the mean and standard deviation of the frame-level descriptors:
\begin{equation}
\begin{aligned}
\boldsymbol{\mu}_S
&=\frac{1}{T}\sum_{t=1}^{T}\mathbf{u}_t,\\
\boldsymbol{\sigma}_S
&=\sqrt{\frac{1}{T}\sum_{t=1}^{T}
(\mathbf{u}_t-\boldsymbol{\mu}_S)^2}.
\end{aligned}
\label{eq:spatial_statistics}
\end{equation}
Both statistics are computed element-wise, with $\boldsymbol{\mu}_S$ capturing the average residual feature responses and $\boldsymbol{\sigma}_S$ measuring their variability across frames.

The mean and standard deviation are concatenated and projected into a video-level spatial embedding:
\begin{equation}
\mathbf{f}_S=
\operatorname{LN}
\left(
\operatorname{GELU}
\left(
\mathbf{W}_P
\operatorname{LN}
\left(
[\boldsymbol{\mu}_S;\boldsymbol{\sigma}_S]
\right)
+\mathbf{b}_P
\right)
\right),
\label{eq:spatial_embedding}
\end{equation}
where $[\cdot;\cdot]$ denotes concatenation and $\mathbf{f}_S\in\mathbb{R}^{d}$ is the video-level spatial representation.

The video-level spatial representation is subsequently mapped to two class logits:
\begin{equation}
\boldsymbol{\ell}_S=\mathbf{W}_S\mathbf{f}_S+\mathbf{b}_S,
\quad \boldsymbol{\ell}_S\in\mathbb{R}^{2}.
\label{eq:spatial_classifier}
\end{equation}

\subsection{Logit Fusion and Training Objective}
\label{sec:fusion}

The temporal and spatial branches characterize video authenticity through multi-order feature dynamics and fine-grained spatial residual patterns, respectively.
To integrate their predictions, we adopt fixed equal-weight fusion of the branch-specific logits:
\begin{equation}
\boldsymbol{\ell}=\frac{1}{2}\left(\boldsymbol{\ell}_T+\boldsymbol{\ell}_S\right).
\label{eq:fusion}
\end{equation}
The fused logits are converted into class probabilities through Softmax:
\begin{equation}
P(y=c\mid\mathbf{X})=\frac{\exp(\ell_c)}{\sum_{j=0}^{1}\exp(\ell_j)},\quad c\in\{0,1\},
\label{eq:prediction}
\end{equation}
where classes $0$ and $1$ correspond to real and AI-generated videos, respectively.
The final prediction is obtained as $\hat{y}=\arg\max_c P(y=c\mid\mathbf{X})$.

During training, we optimize the learnable modules of both branches while keeping the pretrained CLIP visual encoder frozen.
Given a video $\mathbf{X}$ with ground-truth label $y\in\{0,1\}$, the primary classification loss is computed from the fused logits:
\begin{equation}
\mathcal{L}_{\mathrm{fused}}=\operatorname{CE}(\boldsymbol{\ell},y).
\label{eq:fused_loss}
\end{equation}
To provide direct supervision for each branch, we additionally introduce an auxiliary classification loss:
\begin{equation}
\mathcal{L}_{\mathrm{aux}}=\frac{1}{2}\left[\operatorname{CE}(\boldsymbol{\ell}_T,y)+\operatorname{CE}(\boldsymbol{\ell}_S,y)\right].
\label{eq:aux_loss}
\end{equation}
The overall training objective is formulated as
\begin{equation}
\boxed{
\mathcal{L}
=
\mathcal{L}_{\mathrm{fused}}
+
\lambda_{\mathrm{aux}}\mathcal{L}_{\mathrm{aux}}
}
\label{eq:total_loss}
\end{equation}
where $\lambda_{\mathrm{aux}}$ balances the fused and auxiliary classification objectives and is set to $0.30$ in our experiments.
During inference, predictions are obtained solely through the fixed logit fusion without auxiliary loss computation.

\section{Experiments}
\label{sec:experiments}

\subsection{Datasets}
\label{sec:datasets}

\noindent\textbf{Training \& Validation Set.} We use samples from the training split of GenVideo~\cite{chen2024demamba}, with real videos from Youku-mPLUG~\cite{xu2023youku} and AI-generated videos produced by Pika~\cite{pika2022}. We randomly reserve 20\% of the source data as an internal validation set for model selection.

\noindent\textbf{Testing Set.} To evaluate cross-generator generalization, we conduct experiments on five benchmarks comprising 46 generator subsets: GenVideo~\cite{chen2024demamba}, EvalCrafter~\cite{liu2024evalcrafter}, VideoPhy~\cite{bansal2024videophy}, VidProM~\cite{wang2024vidprom}, and GenVidBench~\cite{Ni2025GenVidBenchA6}. Specifically, GenVideo contains 10 subsets generated by Crafter, Gen2, HotShot, LaVie, ModelScope, MoonValley, MorphStudio, Show-1, Sora, and WildScrape. EvalCrafter comprises 14 subsets: VideoCrafter V0.9 (Floor33), MoonValley, Gen2, Gen2-December, Mix-SR, HotShot-XL, Show-1, ModelScope, LaVie-Base, LaVie-Interpolation, PikaLab, VideoCrafter, PikaLab V1.0, and ZeroScope. VideoPhy includes 10 subsets generated by CogVideoX, CogVideoX-5B, Dream-Machine, Gen2, LaVie, OpenSora, Pika, SVD-T2I2V, VideoCrafter2, and ZeroScope. VidProM consists of 6 subsets generated by ModelScope, OpenSora, Pika, StreamingT2V, Text2Video-Zero, and VideoCrafter2. GenVidBench contains 6 subsets generated by CogVideo, SVD, Sora, Mora, MuseV, and Kling. 
Meanwhile, real videos in the testing datasets are sampled from MSR-VTT~\cite{xu2016msr}.

\subsection{Implementation Details.} For each video, we use 8 RGB frames resized to $224\times224$ pixels. We employ a pretrained CLIP~\cite{radford2021learning} ViT-L/14 visual encoder with frozen parameters to extract 768-dimensional frame features, which are projected into a 256-dimensional representation space. The temporal branch employs a single-layer Transformer encoder with four attention heads and a feed-forward dimension of 512. The spatial branch extracts high-pass residuals using $3\times3$ local mean subtraction, followed by a lightweight convolutional encoder and $4\times4$ adaptive average pooling. The resulting frame-level representations are aggregated using their mean and standard deviation across frames. Both branches are jointly trained with cross-entropy losses, using an auxiliary loss weight of 0.3. We train MOTSR on GenVideo with a batch size of 8, a learning rate of $2\times10^{-4}$, and a weight decay of 0.01. Training runs for at most 30 epochs with mixed precision and early stopping based on validation AUC, using a patience of 6 epochs.

\subsection{Baselines}
We compare MOTSR with 18 representative baseline methods spanning image-level forensics, video-level detection, and cross-domain adaptation. Image-based detectors, including FID~\cite{NEURIPS2024_6dddcff5} and NPR~\cite{Tan_2024_CVPR}, identify spatial generation artifacts and extend their predictions to videos through frame-level aggregation. Video-based methods include deepfake detectors (STIL~\cite{10.1145/3474085.3475508}, FTCN~\cite{zheng2021exploring}, TALL~\cite{xu2023tall}, and MINTIME~\cite{10547206}), AI-generated video detectors (AIGVDet~\cite{bai2024ai}, DeMamba~\cite{chen2024demamba}, DeCoF~\cite{Ma2024DetectingAV}, NSG-VD~\cite{zhang2025NSGVD}, ReStraV~\cite{interno2025aigenerated}, TSC-Net~\cite{shang2026temporal}, and RIFT~\cite{anonymous2026rift}), and training-free approaches (D3~\cite{Zheng_2025_ICCV} and STALL~\cite{hayun2026stall}). These methods exploit various forensic characteristics, including spatiotemporal inconsistencies, feature trajectory geometry, frequency-aware temporal patterns, and cross-scale dependencies. Additionally, STPAG~\cite{Rai_2024_CVPR} and LGN-Net~\cite{ZHAO2025125581} from video anomaly detection, together with X-CLIP~\cite{ni2022expanding} from video recognition, are adapted for AI-generated video detection. 
We evaluate detection performance using Average Precision (AP), Area Under the ROC Curve (AUC), and Accuracy (ACC).

\begin{table*}[t]
\centering
\caption{Performance comparison with 18 representative baselines on five AI-generated video detection benchmarks. Each entry reports the mean AP / AUC / ACC (\%). The best and second-best results for each metric are highlighted in bold and underline, respectively. $\dagger$ denotes results reproduced with official code, while $\dagger\dagger$ denotes results reproduced from our implementation.}
\label{tab:main_results}
\setlength{\tabcolsep}{2.5pt}
\footnotesize
\begin{tabular*}{\textwidth}{
@{\extracolsep{\fill}}
l
>{\centering\arraybackslash}p{2.6cm}
>{\centering\arraybackslash}p{2.6cm}
>{\centering\arraybackslash}p{2.6cm}
>{\centering\arraybackslash}p{2.6cm}
>{\centering\arraybackslash}p{2.6cm}
@{}
}
\toprule
\rowcolor{gray!25}
& \textbf{GenVideo}
& \textbf{EvalCrafter}
& \textbf{VideoPhy}
& \textbf{VidProM}
& \textbf{GenVidBench} \\
\rowcolor{gray!25}
\multirow{-2}{*}{\textbf{Method}}
& (AP / AUC / ACC)
& (AP / AUC / ACC)
& (AP / AUC / ACC)
& (AP / AUC / ACC)
& (AP / AUC / ACC) \\
\midrule
\midrule  
\rowcolor{gray!5}
FID\textsuperscript{\textdagger}~\cite{NEURIPS2024_6dddcff5}, NeurIPS 2024 & 88.07 / 87.60 / 54.57 & \underline{95.59} / \underline{95.42} / 63.59 & \underline{94.69} / \underline{94.33} / 65.01 & 88.49 / 87.93 / 54.44 & 65.47 / 63.22 / 57.24 \\
NPR\textsuperscript{\textdagger}~\cite{Tan_2024_CVPR}, CVPR 2024 & 71.26 / 75.31 / 65.41 & 90.07 / 79.54 / 71.36 & 85.35 / 77.10 / 57.00 & 87.75 / 88.33 / 68.04 & 81.05 / 75.92 / 68.39 \\
\rowcolor{gray!5}
STIL\textsuperscript{\textdagger}~\cite{10.1145/3474085.3475508}, ACM MM 2021 & 69.68 / 74.37 / 59.90 & 75.90 / 80.80 / 66.78 & 68.73 / 73.88 / 56.62 & 61.29 / 65.54 / 56.58 & 62.34 / 62.68 / 46.09 \\
FTCN\textsuperscript{\textdagger}~\cite{zheng2021exploring}, ICCV 2021 & 82.81 / 82.60 / 70.52 & 87.42 / 88.06 / 73.87 & 78.29 / 82.10 / 62.43 & 79.33 / 80.65 / 67.23 & 77.29 / 78.81 / 64.88 \\
\rowcolor{gray!5}
TALL\textsuperscript{\textdagger}~\cite{xu2023tall}, ICCV 2023 & 62.25 / 60.20 / 57.47 & 63.13 / 61.39 / 58.42 & 51.98 / 44.65 / 48.78 & 56.85 / 55.03 / 54.02 & 56.36 / 49.92 / 49.23 \\
MINTIME\textsuperscript{\textdagger}~\cite{10547206}, TIFS 2024 & 85.19 / 86.64 / 78.55 & 87.39 / 88.91 / 81.52 & 84.48 / 85.53 / 77.13 & 76.74 / 79.55 / 71.74 & 81.20 / 82.75 / 73.74 \\
\rowcolor{gray!5}
AIGVDet\textsuperscript{\textdagger}~\cite{bai2024ai}, PRCV 2024 & 70.46 / 70.14 / 49.07 & 70.50 / 74.67 / 57.62 & 63.11 / 75.95 / 53.33 & 60.44 / 49.07 / 47.25 & 68.20 / 84.35 / 76.02 \\
DeMamba\textsuperscript{\textdagger}~\cite{chen2024demamba}, arXiv 2024 & 71.90 / 80.80 / 54.12 & 76.04 / 84.37 / 62.45 & 64.91 / 74.12 / 42.29 & 77.50 / 79.61 / 42.59 & 78.46 / 75.56 / 66.73 \\
\rowcolor{gray!5}
DeCoF\textsuperscript{\textdagger\textdagger}~\cite{Ma2024DetectingAV}, ICME 2025 & 81.67 / 92.43 / \underline{87.60} & 85.10 / 93.68 / \underline{89.75} & 48.45 / 79.72 / 63.71 & \underline{90.11} / \underline{90.77} / \underline{85.47} & 85.59 / 85.53 / 70.41 \\
NSG-VD\textsuperscript{\textdagger}~\cite{zhang2025NSGVD}, NeurIPS 2025 & 59.76 / 69.85 / 58.17 & 58.48 / 68.64 / 57.88 & 56.78 / 68.40 / 57.83 & 63.55 / 71.04 / 58.20 & 58.15 / 70.11 / 57.23 \\
\rowcolor{gray!5}
ReStraV\textsuperscript{\textdagger}~\cite{interno2025aigenerated}, NeurIPS 2025 & 90.34 / \underline{92.49} / 56.17 & 90.64 / 92.29 / 63.93 & 87.42 / 88.01 / 62.00 & 77.80 / 77.70 / 57.13 & 81.33 / 82.57 / 51.30 \\
D3\textsuperscript{\textdagger}~\cite{Zheng_2025_ICCV}, ICCV 2025 & \underline{92.16} / 92.20 / 76.19 & 93.64 / 93.36 / 76.88 & 92.37 / 91.93 / 72.84 & 84.73 / 83.26 / 64.16 & \underline{91.05} / \underline{92.24} / \underline{82.89} \\
\rowcolor{gray!5}
STALL\textsuperscript{\textdagger}~\cite{hayun2026stall}, CVPR 2026 & 78.54 / 78.78 / 56.19 & 82.08 / 81.63 / 56.73 & 76.54 / 74.62 / 56.44 & 80.44 / 79.42 / 57.04 & 72.66 / 72.48 / 55.61 \\
STPAG\textsuperscript{\textdagger\textdagger}~\cite{Rai_2024_CVPR}, CVPRW 2024 & 84.17 / 85.19 / 75.65 & 86.94 / 88.43 / 78.38 & 76.21 / 80.45 / 65.18 & 75.91 / 79.10 / 68.26 & 79.68 / 80.03 / 66.59 \\
\rowcolor{gray!5}
LGN-Net\textsuperscript{\textdagger}~\cite{ZHAO2025125581}, ESWA 2025 & 89.59 / 89.50 / 82.59 & 92.94 / 93.30 / 86.09 & 87.74 / 89.74 / \underline{78.07} & 81.98 / 83.57 / 73.29 & 87.10 / 86.79 / 79.79 \\
X-CLIP\textsuperscript{\textdagger}~\cite{ni2022expanding}, ECCV 2022 & 89.62 / 88.87 / 75.34 & 90.28 / 89.38 / 76.82 & 86.66 / 86.88 / 69.26 & 88.05 / 87.34 / 73.37 & 83.57 / 83.64 / 69.86 \\
\rowcolor{gray!5}
TSC-Net\textsuperscript{\textdagger\textdagger}~\cite{shang2026temporal}, NeurIPS 2026 & 92.11 / 91.91 / 72.24 & 93.09 / 93.51 / 76.08 & 88.31 / 89.35 / 68.51 & 83.01 / 84.74 / 65.36 & 90.49 / 91.10 / 71.54\\
RIFT\textsuperscript{\textdagger}~\cite{anonymous2026rift}, ACM MM 2026 & 87.11 / 86.42 / 74.21 & 90.14 / 90.58 / 77.51 & 91.00 / 92.18 / 72.89 & 81.08 / 80.27 / 69.26 & 80.41 / 82.80 / 67.54 \\
\midrule
\midrule
\rowcolor{gray!25}
\textbf{MOTSR} & \textbf{98.90} / \textbf{98.85} / \textbf{92.48} & \textbf{99.20} / \textbf{99.21} / \textbf{94.08} & \textbf{97.45} / \textbf{97.77} / \textbf{84.18} & \textbf{99.09} / \textbf{99.09} / \textbf{92.85} & \textbf{97.06} / \textbf{96.97} / \textbf{85.05} \\
\bottomrule
\end{tabular*}
\end{table*}

\subsection{Quantitative Results}

Table~\ref{tab:main_results} presents the performance comparison between MOTSR and 18 representative baselines across five AI-generated video detection benchmarks. MOTSR consistently achieves the highest AP, AUC, and ACC on all five benchmarks, with average scores of 98.34\%, 98.38\%, and 89.73\%, respectively. Compared with the strongest competing baseline for each benchmark and metric, MOTSR improves AP by 2.76\%--8.98\%, AUC by 3.44\%--8.32\%, and ACC by 2.16\%--7.38\%. Notably, on VidProM, MOTSR outperforms DeCoF by 8.98\%, 8.32\%, and 7.38\% in AP, AUC, and ACC, respectively. On VideoPhy, MOTSR achieves 97.45\% AP and 97.77\% AUC, surpassing the strongest baseline, FID, by 2.76\% and 3.44\%. These consistent improvements across diverse video generation benchmarks demonstrate the effectiveness of MOTSR in generalizing to different generation sources.

Further comparisons reveal notable differences among existing detection paradigms. Image-based methods such as FID achieve competitive AP and AUC on EvalCrafter and VideoPhy, but exhibit substantially lower ACC, suggesting sensitivity to the classification threshold despite strong ranking performance. Temporal-oriented methods, including D3 and ReStraV, achieve promising results on several benchmarks, while recent approaches such as TSC-Net and RIFT further explore frequency-aware temporal representations and cross-scale relationships. Nevertheless, their performance remains below that of MOTSR across all five benchmarks. 
These improvements suggest the effectiveness of combining learned multi-order temporal dynamics with fine-grained spatial residual representations.
By learning directly from first- and second-order feature differences, MOTSR can preserve discriminative temporal variations that may be obscured by compact statistical descriptors. Meanwhile, the spatial residual branch provides additional frame-level characteristics through high-pass filtering, allowing the two branches to capture different aspects of video authenticity.

\begin{table*}[t]
\centering
\caption{Ablation study of MOTSR on five AI-generated video detection benchmarks. Each entry reports the mean AP / AUC / ACC (\%). The best and second-best results for each metric are highlighted in bold and underline, respectively.}
\label{tab:ablation_results}

\setlength{\tabcolsep}{2.5pt}
\footnotesize

\begin{tabular*}{\textwidth}{
@{\extracolsep{\fill}}
l
>{\centering\arraybackslash}p{2.6cm}
>{\centering\arraybackslash}p{2.6cm}
>{\centering\arraybackslash}p{2.6cm}
>{\centering\arraybackslash}p{2.6cm}
>{\centering\arraybackslash}p{2.6cm}
@{}
}
\toprule
\rowcolor{gray!25}
& \textbf{GenVideo}
& \textbf{EvalCrafter}
& \textbf{VideoPhy}
& \textbf{VidProM}
& \textbf{GenVidBench} \\
\rowcolor{gray!25}
\multirow{-2}{*}{\textbf{Variant}}
& (AP / AUC / ACC)
& (AP / AUC / ACC)
& (AP / AUC / ACC)
& (AP / AUC / ACC)
& (AP / AUC / ACC) \\
\midrule
\midrule
\rowcolor{gray!5}
MOTSR (Spatial)
& 96.79 / 96.11 / 81.55
& 97.61 / 97.08 / 85.02
& 95.27 / 94.57 / 77.19
& 94.99 / 93.97 / 77.72
& 94.43 / 93.71 / 74.09 \\

MOTSR (Temporal)
& 97.03 / 97.03 / 91.01
& 97.62 / 97.69 / 92.14
& 92.76 / 93.64 / \textbf{84.34}
& 97.71 / 97.73 / 92.09
& 91.96 / 91.99 / 83.66 \\

\rowcolor{gray!5}
MOTSR (w/o D1)
& 98.36 / 98.26 / 92.35
& 98.70 / 98.67 / 93.72
& 95.60 / 96.25 / 83.76
& 98.74 / 98.72 / \textbf{93.55}
& 95.83 / 95.83 / 84.61 \\

MOTSR (w/o D2)
& 97.95 / 97.86 / 90.17
& 98.45 / 98.45 / 92.17
& 93.22 / 93.94 / 78.77
& 98.31 / 98.27 / 91.50
& 94.51 / 94.56 / 80.93 \\

\rowcolor{gray!5}
MOTSR (w/o D1 \& D2)
& 98.14 / 97.99 / 91.90
& 98.63 / 98.53 / 93.66
& 94.47 / 95.09 / 82.32
& 98.49 / 98.41 / 92.98
& 95.10 / 94.96 / 83.36 \\

MOTSR (w/o Aux)
& 98.43 / 98.39 / \textbf{92.76}
& 98.74 / 98.72 / 94.01
& 94.16 / 94.07 / 83.90
& 98.39 / 98.32 / \underline{93.15}
& 95.85 / 96.05 / \underline{84.85} \\

\rowcolor{gray!5}
MOTSR (w/o HP)
& \underline{98.87} / \underline{98.84} / 92.39
& \underline{99.15} / \underline{99.14} / \textbf{94.15}
& \underline{96.67} / \underline{97.03} / 82.91
& \underline{99.00} / \underline{98.98} / 92.93
& \underline{96.90} / \underline{96.90} / 84.21 \\

\midrule
\midrule
\rowcolor{gray!25}
\textbf{MOTSR}
& \textbf{98.90} / \textbf{98.85} / \underline{92.48}
& \textbf{99.20} / \textbf{99.21} / \underline{94.08}
& \textbf{97.45} / \textbf{97.77} / \underline{84.18}
& \textbf{99.09} / \textbf{99.09} / 92.85
& \textbf{97.06} / \textbf{96.97} / \textbf{85.05} \\
\bottomrule
\end{tabular*}
\end{table*}

\subsection{Ablation Study}

To investigate the contribution of each component in MOTSR, we conduct extensive ablation experiments across five benchmarks, as summarized in Table~\ref{tab:ablation_results}. We first evaluate the temporal and spatial branches independently. The temporal branch achieves an average AP of 95.42\% and AUC of 95.62\%, while the spatial branch obtains 95.82\% and 95.09\%, respectively. Although both branches demonstrate competitive detection capabilities, their combination consistently improves AP and AUC across all five benchmarks. The complete MOTSR achieves an average AP of 98.34\% and AUC of 98.38\%, exceeding the best individual branch by 2.52\% and 2.76\%, respectively. These results indicate that learned temporal dynamics and spatial residual representations capture complementary characteristics that benefit video authenticity discrimination.

We further examine the effectiveness of multi-order temporal dynamics by removing the first-order differences (w/o D1), second-order differences (w/o D2), or both (w/o D1 \& D2). Removing first-order differences reduces the average AP and AUC by 0.89\% and 0.83\%, respectively, whereas removing second-order differences leads to larger decreases of 1.85\% and 1.76\%. Excluding both difference orders also degrades performance, resulting in reductions of 1.37\% in AP and 1.38\%s in AUC. These findings demonstrate the importance of explicitly incorporating temporal feature differences beyond the original frame representations. In particular, the greater degradation caused by removing second-order differences suggests that higher-order changes provide valuable discriminative patterns for distinguishing real and AI-generated videos.

Finally, we analyze the effects of auxiliary supervision and high-pass residual extraction. Removing the auxiliary classification losses (w/o Aux) decreases the average AP and AUC by 1.23\% and 1.27\%, indicating that branch-specific supervision benefits the learning of discriminative representations. Replacing high-pass residuals with the original RGB inputs (w/o HP) produces smaller but consistent reductions in AP and AUC across all five benchmarks. The average AP and AUC decrease by 0.22\% and 0.20\%, with more pronounced reductions of 0.78\% and 0.74\% on VideoPhy. This suggests that explicit high-pass filtering provides additional benefits beyond direct RGB feature learning, particularly for certain generation sources. Although individual ablations occasionally achieve slightly higher ACC, the complete MOTSR delivers the strongest AP and AUC across all benchmarks, supporting the overall effectiveness of its component design.

\section{Conclusion}
In this paper, we proposed MOTSR, a dual-branch framework for generalizable AI-generated video detection by integrating multi-order temporal dynamics with spatial residual representations. MOTSR learns temporal variations from original visual features and their first- and second-order differences, while extracting fine-grained spatial characteristics from high-pass residuals. The two branches jointly contribute to video authenticity discrimination by capturing distinct temporal and spatial patterns. Extensive experiments on five benchmarks covering 46 generator subsets demonstrate that MOTSR consistently outperforms 18 representative baselines, achieving an average AP of 98.34\%, AUC of 98.38\%, and ACC of 89.73\%. Ablation studies further confirm the contributions of multi-order temporal modeling, spatial residual representations, and their integration. These results highlight the effectiveness of combining temporal dynamics and spatial residuals for generalizable AI-generated video detection.

\section*{LLM Usage Statement}
Google Gemini 3 was used solely for English language editing, including grammar correction, sentence restructuring, and improving the clarity and readability of the manuscript. All scientific contributions, experimental results, and conclusions were developed and verified by the authors, who take full responsibility for the content.

{
    \small
    \bibliographystyle{ieeenat_fullname}
    \bibliography{main}
}

\clearpage
\setcounter{page}{1}
\maketitlesupplementary

\section{Additional Experiments}

\begin{table*}
\centering
\caption{Robustness comparison under 12 video perturbations. Each cell reports AP (top), AUC (middle), and ACC (bottom), all in \%. The best and second-best results for each metric are highlighted in bold and underline, respectively.}
\label{tab:robustness}
\newcommand{\RobustCell}[3]{\shortstack[c]{#1\\#2\\#3}}
\setlength{\tabcolsep}{1pt}
\renewcommand{\arraystretch}{1.10}
\scriptsize
\begin{adjustbox}{max width=\textwidth}
\begin{tabular}{@{}>{\raggedright\arraybackslash}m{3cm}*{11}{>{\centering\arraybackslash}m{1.15cm}}>{\centering\arraybackslash}m{1.45cm}@{}}
\toprule
\rowcolor{gray!25}
\textbf{Method} & \textbf{\shortstack[c]{H.264\\QP23}} & \textbf{\shortstack[c]{H.264\\QP30}} & \textbf{\shortstack[c]{H.264\\QP38}} & \textbf{\shortstack[c]{H.265\\QP28}} & \textbf{\shortstack[c]{H.265\\QP34}} & \textbf{\shortstack[c]{H.265\\QP40}} & \textbf{720p} & \textbf{FPS24} & \textbf{Gray} & \textbf{Social} & \textbf{TikTok} & \textbf{HeavyPost} \\
\midrule
\rowcolor{gray!5}
FID\textsuperscript{\textdagger}~\cite{NEURIPS2024_6dddcff5}, NeurIPS 2024 & \RobustCell{72.26}{68.31}{60.96} & \RobustCell{71.95}{67.54}{60.34} & \RobustCell{70.59}{65.96}{59.37} & \RobustCell{72.16}{67.78}{60.55} & \RobustCell{71.22}{66.68}{60.10} & \RobustCell{69.61}{64.81}{59.61} & \RobustCell{70.87}{66.53}{60.60} & \RobustCell{72.19}{67.79}{60.60} & \RobustCell{56.04}{51.05}{60.60} & \RobustCell{70.07}{65.66}{60.03} & \RobustCell{71.41}{66.48}{60.41} & \RobustCell{82.98}{79.74}{60.41} \\
ReStraV\textsuperscript{\textdagger}~\cite{interno2025aigenerated}, NeurIPS 2025 & \RobustCell{90.42}{92.48}{56.07} & \RobustCell{89.97}{92.22}{55.68} & \RobustCell{90.49}{92.45}{55.80} & \RobustCell{90.18}{92.29}{56.16} & \RobustCell{90.84}{92.56}{56.90} & \RobustCell{90.05}{92.10}{56.58} & \RobustCell{90.05}{92.28}{55.96} & \RobustCell{76.48}{78.26}{54.85} & \RobustCell{90.38}{92.47}{56.28} & \RobustCell{74.75}{76.33}{53.36} & \RobustCell{90.21}{92.24}{56.50} & \RobustCell{\underline{91.13}}{\underline{93.69}}{54.41} \\
\rowcolor{gray!5}
DeCoF\textsuperscript{\textdagger\textdagger}~\cite{Ma2024DetectingAV}, ICME 2025 & \RobustCell{\underline{93.12}}{\underline{95.57}}{\textbf{90.53}} & \RobustCell{\underline{93.27}}{\underline{95.79}}{\textbf{84.87}} & \RobustCell{\underline{92.07}}{\underline{95.00}}{73.47} & \RobustCell{\underline{93.33}}{\underline{95.59}}{\underline{89.45}} & \RobustCell{\underline{92.73}}{\underline{95.25}}{\underline{85.68}} & \RobustCell{\underline{92.09}}{\underline{94.70}}{\underline{82.92}} & \RobustCell{\underline{96.28}}{\underline{97.54}}{\underline{91.93}} & \RobustCell{80.51}{\underline{94.53}}{\textbf{90.35}} & \RobustCell{\underline{94.34}}{\underline{95.90}}{\textbf{97.53}} & \RobustCell{84.30}{\underline{96.17}}{\underline{88.57}} & \RobustCell{\underline{91.59}}{\underline{95.38}}{\textbf{87.25}} & \RobustCell{81.01}{86.07}{\textbf{97.02}} \\
D3\textsuperscript{\textdagger}~\cite{Zheng_2025_ICCV}, ICCV 2025 & \RobustCell{91.28}{91.79}{83.55} & \RobustCell{91.19}{91.74}{83.69} & \RobustCell{90.57}{91.34}{\textbf{83.34}} & \RobustCell{90.93}{91.42}{83.77} & \RobustCell{90.26}{91.02}{83.13} & \RobustCell{88.98}{89.99}{81.92} & \RobustCell{91.24}{91.76}{83.80} & \RobustCell{\underline{90.78}}{91.21}{82.89} & \RobustCell{89.57}{90.12}{81.34} & \RobustCell{\underline{90.68}}{91.27}{83.44} & \RobustCell{90.74}{91.37}{83.13} & \RobustCell{90.31}{91.10}{83.36} \\
\midrule
\rowcolor{gray!25}
\textbf{MOTSR} & \RobustCell{\textbf{98.61}}{\textbf{98.60}}{\underline{88.98}} & \RobustCell{\textbf{98.24}}{\textbf{98.20}}{\underline{84.70}} & \RobustCell{\textbf{97.80}}{\textbf{97.65}}{\underline{79.16}} & \RobustCell{\textbf{98.63}}{\textbf{98.59}}{\textbf{90.19}} & \RobustCell{\textbf{98.31}}{\textbf{98.22}}{\textbf{89.06}} & \RobustCell{\textbf{97.40}}{\textbf{97.15}}{\textbf{88.17}} & \RobustCell{\textbf{99.08}}{\textbf{99.03}}{\textbf{92.96}} & \RobustCell{\textbf{95.21}}{\textbf{95.35}}{\underline{86.90}} & \RobustCell{\textbf{98.87}}{\textbf{98.83}}{\underline{93.81}} & \RobustCell{\textbf{96.44}}{\textbf{96.33}}{\textbf{89.21}} & \RobustCell{\textbf{98.11}}{\textbf{98.20}}{\underline{85.85}} & \RobustCell{\textbf{96.75}}{\textbf{96.47}}{\underline{89.67}} \\
\bottomrule
\end{tabular}
\end{adjustbox}
\end{table*}

\subsection{Robustness Evaluation}
To evaluate the robustness of MOTSR against common video transformations, we conduct experiments under 12 perturbation settings on the GenVideo benchmark, as shown in Table~\ref{tab:robustness}. These include H.264 compression at QP values of 23, 30, and 38; H.265 compression at QP values of 28, 34, and 40; resolution scaling to 720p; frame-rate conversion to 24 FPS; grayscale conversion (Gray); social-media simulation (Social); TikTok-style rendering (TikTok); and heavy post-processing (HeavyPost). Specifically, Social combines 720p resizing, 30 FPS conversion, YUV420p formatting, and H.264 re-encoding at CRF 30. TikTok applies bilateral filtering with a kernel diameter of 9 and spatial/color sigma values of 75, while HeavyPost combines contrast enhancement, sharpening, and additive Gaussian noise with a standard deviation of 15. 
We compare MOTSR with FID, ReStraV, DeCoF, and D3 in terms of AP, AUC, and ACC, macro-averaged over 10 generator subsets.

MOTSR achieves the highest AP and AUC across all 12 perturbation settings, averaging 97.79\% and 97.72\%, respectively. Under H.264 compression, increasing QP from 23 to 38 reduces AP from 98.61\% to 97.80\% and AUC from 98.60\% to 97.65\%, while similar trends are observed under H.265 compression. Notably, MOTSR maintains AP and AUC above 97\% even under the strongest compression settings. Resolution scaling, grayscale conversion, and TikTok-style rendering cause relatively limited degradation, with AP and AUC remaining above 98\%. In contrast, frame-rate conversion produces the lowest AP and AUC of 95.21\% and 95.35\%, respectively, while Social and HeavyPost yield AUC scores of 96.33\% and 96.47\%. Regarding classification accuracy, MOTSR ranks first in five settings and second in the remaining seven. Although its ACC drops to 79.16\% under H.264 compression at QP 38, the corresponding AUC remains at 97.65\%, indicating that strong compression affects fixed-threshold classification more substantially than ranking-based discrimination. 
Overall, these results demonstrate that MOTSR preserves strong discriminative performance across diverse video transformations, despite the relatively greater challenges posed by frame-rate conversion and compound post-processing.
This further highlights the robustness of its combined spatial and multi-order temporal representations under diverse video post-processing conditions.

\providecommand{\MOTSRMethodCell}[1]{#1}
\providecommand{\MOTSRDualCell}[2]{\shortstack[c]{#1 \\ #2}}

\begin{table*}
\centering
\caption{Per-generator comparison on GenVideo. Each cell reports AP (top) and AUC (bottom) (\%).}
\label{tab:appendix_genvideo}
\footnotesize
\setlength{\tabcolsep}{2.0pt}
\renewcommand{\arraystretch}{1.10}
\begin{adjustbox}{max width=\textwidth}
\begin{tabular}{@{}>{\raggedright\arraybackslash}m{3.65cm}*{11}{>{\centering\arraybackslash}m{1.02cm}}@{}}
\toprule
\rowcolor{gray!25}
\textbf{Method} & \textbf{MS} & \textbf{MPS} & \textbf{MV} & \textbf{HotShot} & \textbf{Show-1} & \textbf{Gen2} & \textbf{Crafter} & \textbf{LaVie} & \textbf{Sora} & \textbf{WS} & \textbf{Mean} \\
\midrule
\rowcolor{gray!5}
\MOTSRMethodCell{FID\textsuperscript{\textdagger}~\cite{NEURIPS2024_6dddcff5}, NeurIPS 2024} & \MOTSRDualCell{91.50}{90.94} & \MOTSRDualCell{92.24}{91.93} & \MOTSRDualCell{93.67}{93.70} & \MOTSRDualCell{86.10}{85.77} & \MOTSRDualCell{90.61}{91.19} & \MOTSRDualCell{93.27}{93.16} & \MOTSRDualCell{92.41}{92.02} & \MOTSRDualCell{83.68}{82.57} & \MOTSRDualCell{74.95}{73.45} & \MOTSRDualCell{82.24}{81.30} & \MOTSRDualCell{88.07}{87.60} \\
\MOTSRMethodCell{NPR\textsuperscript{\textdagger}~\cite{Tan_2024_CVPR}, CVPR 2024} & \MOTSRDualCell{84.67}{93.92} & \MOTSRDualCell{96.53}{\underline{99.38}} & \MOTSRDualCell{96.79}{\underline{99.92}} & \MOTSRDualCell{40.17}{26.83} & \MOTSRDualCell{21.61}{18.99} & \MOTSRDualCell{96.35}{98.78} & \MOTSRDualCell{97.02}{\underline{99.24}} & \MOTSRDualCell{22.37}{42.32} & \MOTSRDualCell{90.55}{\underline{97.56}} & \MOTSRDualCell{66.51}{76.12} & \MOTSRDualCell{71.26}{75.31} \\
\rowcolor{gray!5}
\MOTSRMethodCell{STIL\textsuperscript{\textdagger}~\cite{10.1145/3474085.3475508}, ACM MM 2021} & \MOTSRDualCell{88.21}{86.48} & \MOTSRDualCell{88.68}{88.75} & \MOTSRDualCell{73.07}{82.77} & \MOTSRDualCell{56.91}{60.00} & \MOTSRDualCell{62.07}{68.71} & \MOTSRDualCell{83.96}{86.67} & \MOTSRDualCell{64.87}{73.56} & \MOTSRDualCell{65.54}{72.67} & \MOTSRDualCell{49.86}{54.18} & \MOTSRDualCell{63.60}{69.94} & \MOTSRDualCell{69.68}{74.37} \\
\MOTSRMethodCell{FTCN\textsuperscript{\textdagger}~\cite{zheng2021exploring}, ICCV 2021} & \MOTSRDualCell{70.01}{69.76} & \MOTSRDualCell{83.59}{83.25} & \MOTSRDualCell{97.07}{97.18} & \MOTSRDualCell{87.42}{88.69} & \MOTSRDualCell{93.30}{93.45} & \MOTSRDualCell{91.86}{93.33} & \MOTSRDualCell{91.72}{91.62} & \MOTSRDualCell{84.16}{84.70} & \MOTSRDualCell{44.48}{38.30} & \MOTSRDualCell{84.46}{85.74} & \MOTSRDualCell{82.81}{82.60} \\
\rowcolor{gray!5}
\MOTSRMethodCell{TALL\textsuperscript{\textdagger}~\cite{xu2023tall}, ICCV 2023} & \MOTSRDualCell{51.11}{58.46} & \MOTSRDualCell{63.63}{60.54} & \MOTSRDualCell{92.09}{83.24} & \MOTSRDualCell{44.00}{45.21} & \MOTSRDualCell{51.06}{46.24} & \MOTSRDualCell{93.47}{73.30} & \MOTSRDualCell{87.85}{66.37} & \MOTSRDualCell{59.07}{48.40} & \MOTSRDualCell{15.82}{66.36} & \MOTSRDualCell{64.43}{53.84} & \MOTSRDualCell{62.25}{60.20} \\
\MOTSRMethodCell{MINTIME\textsuperscript{\textdagger}~\cite{10547206}, TIFS 2024} & \MOTSRDualCell{79.27}{81.27} & \MOTSRDualCell{82.03}{85.48} & \MOTSRDualCell{89.80}{90.97} & \MOTSRDualCell{87.68}{90.34} & \MOTSRDualCell{89.23}{90.89} & \MOTSRDualCell{88.26}{88.80} & \MOTSRDualCell{87.34}{89.77} & \MOTSRDualCell{82.48}{83.86} & \MOTSRDualCell{80.75}{79.27} & \MOTSRDualCell{85.10}{85.71} & \MOTSRDualCell{85.19}{86.64} \\
\rowcolor{gray!5}
\MOTSRMethodCell{AIGVDet\textsuperscript{\textdagger}~\cite{bai2024ai}, PRCV 2024} & \MOTSRDualCell{70.91}{68.05} & \MOTSRDualCell{67.93}{79.42} & \MOTSRDualCell{56.22}{59.41} & \MOTSRDualCell{51.81}{74.67} & \MOTSRDualCell{72.59}{70.29} & \MOTSRDualCell{89.98}{71.62} & \MOTSRDualCell{75.87}{69.77} & \MOTSRDualCell{88.62}{79.55} & \MOTSRDualCell{65.70}{60.79} & \MOTSRDualCell{64.96}{67.82} & \MOTSRDualCell{70.46}{70.14} \\
\MOTSRMethodCell{DeMamba\textsuperscript{\textdagger}~\cite{chen2024demamba}, arXiv 2024} & \MOTSRDualCell{41.96}{80.53} & \MOTSRDualCell{97.07}{95.52} & \MOTSRDualCell{84.64}{99.90} & \MOTSRDualCell{67.63}{59.49} & \MOTSRDualCell{45.07}{49.34} & \MOTSRDualCell{96.11}{99.10} & \MOTSRDualCell{\underline{98.26}}{97.99} & \MOTSRDualCell{81.49}{63.25} & \MOTSRDualCell{28.79}{91.76} & \MOTSRDualCell{78.00}{71.15} & \MOTSRDualCell{71.90}{80.80} \\
\rowcolor{gray!5}
\MOTSRMethodCell{DeCoF\textsuperscript{\textdagger\textdagger}~\cite{Ma2024DetectingAV}, ICME 2025} & \MOTSRDualCell{91.18}{95.49} & \MOTSRDualCell{91.69}{96.87} & \MOTSRDualCell{98.68}{99.60} & \MOTSRDualCell{76.02}{90.22} & \MOTSRDualCell{48.99}{77.86} & \MOTSRDualCell{98.28}{98.94} & \MOTSRDualCell{94.67}{96.63} & \MOTSRDualCell{77.79}{84.62} & \MOTSRDualCell{55.76}{96.36} & \MOTSRDualCell{73.68}{87.72} & \MOTSRDualCell{81.67}{92.43} \\
\MOTSRMethodCell{NSG-VD\textsuperscript{\textdagger}~\cite{zhang2025NSGVD}, NeurIPS 2025} & \MOTSRDualCell{61.45}{71.56} & \MOTSRDualCell{62.22}{72.74} & \MOTSRDualCell{52.92}{61.30} & \MOTSRDualCell{61.87}{73.49} & \MOTSRDualCell{57.69}{70.96} & \MOTSRDualCell{48.50}{57.15} & \MOTSRDualCell{68.90}{78.07} & \MOTSRDualCell{56.72}{66.57} & \MOTSRDualCell{62.74}{76.41} & \MOTSRDualCell{64.56}{70.26} & \MOTSRDualCell{59.76}{69.85} \\
\rowcolor{gray!5}
\MOTSRMethodCell{ReStraV\textsuperscript{\textdagger}~\cite{interno2025aigenerated}, NeurIPS 2025} & \MOTSRDualCell{\underline{95.34}}{\underline{96.84}} & \MOTSRDualCell{\underline{97.22}}{98.20} & \MOTSRDualCell{97.43}{96.95} & \MOTSRDualCell{\textbf{99.19}}{\textbf{99.27}} & \MOTSRDualCell{74.52}{79.65} & \MOTSRDualCell{\underline{99.92}}{\underline{99.93}} & \MOTSRDualCell{71.28}{77.40} & \MOTSRDualCell{\underline{96.80}}{\textbf{97.75}} & \MOTSRDualCell{\underline{97.99}}{97.35} & \MOTSRDualCell{73.75}{81.55} & \MOTSRDualCell{90.34}{\underline{92.49}} \\
\MOTSRMethodCell{D3\textsuperscript{\textdagger}~\cite{Zheng_2025_ICCV}, ICCV 2025} & \MOTSRDualCell{85.59}{86.00} & \MOTSRDualCell{94.07}{93.62} & \MOTSRDualCell{96.22}{95.74} & \MOTSRDualCell{\underline{97.09}}{96.96} & \MOTSRDualCell{95.29}{94.03} & \MOTSRDualCell{94.65}{93.93} & \MOTSRDualCell{96.46}{96.21} & \MOTSRDualCell{88.22}{88.93} & \MOTSRDualCell{87.71}{88.93} & \MOTSRDualCell{86.30}{87.60} & \MOTSRDualCell{\underline{92.16}}{92.20} \\
\rowcolor{gray!5}
\MOTSRMethodCell{STALL\textsuperscript{\textdagger}~\cite{hayun2026stall}, CVPR 2026} & \MOTSRDualCell{77.75}{77.64} & \MOTSRDualCell{83.60}{82.60} & \MOTSRDualCell{75.54}{72.03} & \MOTSRDualCell{77.79}{78.79} & \MOTSRDualCell{80.20}{81.79} & \MOTSRDualCell{88.40}{87.32} & \MOTSRDualCell{78.02}{80.05} & \MOTSRDualCell{84.22}{84.73} & \MOTSRDualCell{73.46}{70.50} & \MOTSRDualCell{66.43}{72.32} & \MOTSRDualCell{78.54}{78.78} \\
\MOTSRMethodCell{STPAG\textsuperscript{\textdagger\textdagger}~\cite{Rai_2024_CVPR}, CVPRW 2024} & \MOTSRDualCell{78.89}{79.46} & \MOTSRDualCell{83.06}{83.59} & \MOTSRDualCell{94.71}{95.42} & \MOTSRDualCell{86.76}{88.86} & \MOTSRDualCell{94.14}{95.31} & \MOTSRDualCell{89.72}{92.06} & \MOTSRDualCell{89.91}{90.77} & \MOTSRDualCell{82.97}{83.20} & \MOTSRDualCell{56.37}{56.09} & \MOTSRDualCell{85.18}{87.13} & \MOTSRDualCell{84.17}{85.19} \\
\rowcolor{gray!5}
\MOTSRMethodCell{LGN-Net\textsuperscript{\textdagger}~\cite{ZHAO2025125581}, ESWA 2025} & \MOTSRDualCell{88.40}{88.07} & \MOTSRDualCell{89.38}{88.72} & \MOTSRDualCell{97.11}{97.16} & \MOTSRDualCell{96.37}{\underline{97.34}} & \MOTSRDualCell{\underline{96.25}}{\underline{96.91}} & \MOTSRDualCell{95.14}{96.43} & \MOTSRDualCell{95.14}{94.65} & \MOTSRDualCell{88.13}{88.48} & \MOTSRDualCell{58.63}{54.97} & \MOTSRDualCell{\underline{91.36}}{\underline{92.30}} & \MOTSRDualCell{89.59}{89.50} \\
\MOTSRMethodCell{X-CLIP\textsuperscript{\textdagger}~\cite{ni2022expanding}, ECCV 2022} & \MOTSRDualCell{79.84}{80.51} & \MOTSRDualCell{87.54}{86.14} & \MOTSRDualCell{95.53}{95.12} & \MOTSRDualCell{90.71}{91.51} & \MOTSRDualCell{94.54}{94.69} & \MOTSRDualCell{88.69}{88.96} & \MOTSRDualCell{93.50}{92.84} & \MOTSRDualCell{86.28}{85.04} & \MOTSRDualCell{64.23}{64.09} & \MOTSRDualCell{88.54}{87.93} & \MOTSRDualCell{89.62}{88.87} \\
\rowcolor{gray!5}
\MOTSRMethodCell{TSC-Net\textsuperscript{\textdagger\textdagger}~\cite{shang2026temporal}, NeurIPS 2026} & \MOTSRDualCell{86.20}{85.28} & \MOTSRDualCell{86.66}{85.67} & \MOTSRDualCell{98.50}{98.64} & \MOTSRDualCell{91.01}{93.77} & \MOTSRDualCell{95.50}{95.43} & \MOTSRDualCell{98.43}{98.51} & \MOTSRDualCell{94.00}{93.95} & \MOTSRDualCell{88.99}{88.21} & \MOTSRDualCell{91.49}{88.46} & \MOTSRDualCell{90.36}{91.23} & \MOTSRDualCell{92.11}{91.91} \\
\MOTSRMethodCell{RIFT\textsuperscript{\textdagger}~\cite{anonymous2026rift}, ACM MM 2026} & \MOTSRDualCell{94.99}{94.21} & \MOTSRDualCell{83.76}{84.97} & \MOTSRDualCell{\underline{99.69}}{99.76} & \MOTSRDualCell{40.08}{35.89} & \MOTSRDualCell{94.53}{94.42} & \MOTSRDualCell{99.84}{99.84} & \MOTSRDualCell{87.21}{89.72} & \MOTSRDualCell{89.94}{89.07} & \MOTSRDualCell{97.84}{97.07} & \MOTSRDualCell{83.26}{79.27} & \MOTSRDualCell{87.11}{86.42} \\
\midrule
\rowcolor{gray!25}
\MOTSRMethodCell{\textbf{MOTSR}} & \MOTSRDualCell{\textbf{99.77}}{\textbf{99.77}} & \MOTSRDualCell{\textbf{99.47}}{\textbf{99.43}} & \MOTSRDualCell{\textbf{100.00}}{\textbf{100.00}} & \MOTSRDualCell{97.06}{97.03} & \MOTSRDualCell{\textbf{97.20}}{\textbf{97.19}} & \MOTSRDualCell{\textbf{99.95}}{\textbf{99.95}} & \MOTSRDualCell{\textbf{99.95}}{\textbf{99.95}} & \MOTSRDualCell{\textbf{97.72}}{\underline{97.51}} & \MOTSRDualCell{\textbf{100.00}}{\textbf{100.00}} & \MOTSRDualCell{\textbf{97.83}}{\textbf{97.69}} & \MOTSRDualCell{\textbf{98.90}}{\textbf{98.85}} \\
\bottomrule
\end{tabular}
\end{adjustbox}
\end{table*}

\begin{table*}
\centering
\caption{Per-generator comparison on EvalCrafter. Each cell reports AP (top) and AUC (bottom) (\%).}
\label{tab:appendix_evalcrafter}
\small
\setlength{\tabcolsep}{2pt}
\renewcommand{\arraystretch}{1.10}
\begin{adjustbox}{max width=\textwidth}
\begin{tabular}{@{}>{\raggedright\arraybackslash}m{3.65cm}*{15}{>{\centering\arraybackslash}m{1.05cm}}@{}}
\toprule
\rowcolor{gray!25}
\textbf{Method} & \textbf{Floor33} & \textbf{Gen2} & \textbf{Gen2-D} & \textbf{HS-XL} & \textbf{LaVie-B} & \textbf{LaVie-I} & \textbf{Mix-SR} & \textbf{MS} & \textbf{MV} & \textbf{PKL} & \textbf{PKL-V1} & \textbf{Show-1} & \textbf{VC} & \textbf{ZS} & \textbf{Mean} \\
\midrule
\rowcolor{gray!5}
\MOTSRMethodCell{FID\textsuperscript{\textdagger}~\cite{NEURIPS2024_6dddcff5}, NeurIPS 2024} & \MOTSRDualCell{96.40}{96.26} & \MOTSRDualCell{97.36}{97.46} & \MOTSRDualCell{98.68}{98.58} & \MOTSRDualCell{89.90}{90.05} & \MOTSRDualCell{92.92}{92.32} & \MOTSRDualCell{84.19}{83.42} & \MOTSRDualCell{98.51}{98.23} & \MOTSRDualCell{95.74}{95.27} & \MOTSRDualCell{98.29}{98.28} & \MOTSRDualCell{99.49}{99.48} & \MOTSRDualCell{99.17}{99.24} & \MOTSRDualCell{\underline{96.77}}{\underline{96.79}} & \MOTSRDualCell{95.71}{95.26} & \MOTSRDualCell{95.18}{95.29} & \MOTSRDualCell{\underline{95.59}}{\underline{95.42}} \\
\MOTSRMethodCell{NPR\textsuperscript{\textdagger}~\cite{Tan_2024_CVPR}, CVPR 2024} & \MOTSRDualCell{\textbf{99.77}}{\underline{99.38}} & \MOTSRDualCell{99.34}{97.74} & \MOTSRDualCell{\underline{99.95}}{99.80} & \MOTSRDualCell{47.39}{26.83} & \MOTSRDualCell{76.45}{50.23} & \MOTSRDualCell{72.23}{36.00} & \MOTSRDualCell{\underline{99.67}}{\underline{99.22}} & \MOTSRDualCell{\underline{98.54}}{93.92} & \MOTSRDualCell{\underline{99.96}}{\underline{99.92}} & \MOTSRDualCell{99.97}{99.92} & \MOTSRDualCell{\underline{99.93}}{99.71} & \MOTSRDualCell{69.82}{18.99} & \MOTSRDualCell{\underline{99.68}}{\underline{99.25}} & \MOTSRDualCell{\underline{98.21}}{92.60} & \MOTSRDualCell{90.07}{79.54} \\
\rowcolor{gray!5}
\MOTSRMethodCell{STIL\textsuperscript{\textdagger}~\cite{10.1145/3474085.3475508}, ACM MM 2021} & \MOTSRDualCell{90.42}{90.14} & \MOTSRDualCell{90.59}{91.40} & \MOTSRDualCell{68.07}{79.25} & \MOTSRDualCell{59.36}{61.62} & \MOTSRDualCell{65.96}{73.63} & \MOTSRDualCell{66.02}{71.23} & \MOTSRDualCell{65.41}{74.22} & \MOTSRDualCell{89.20}{87.28} & \MOTSRDualCell{74.71}{84.22} & \MOTSRDualCell{95.86}{97.82} & \MOTSRDualCell{79.97}{88.50} & \MOTSRDualCell{60.21}{66.68} & \MOTSRDualCell{67.14}{74.49} & \MOTSRDualCell{89.73}{90.77} & \MOTSRDualCell{75.90}{80.80} \\
\MOTSRMethodCell{FTCN\textsuperscript{\textdagger}~\cite{zheng2021exploring}, ICCV 2021} & \MOTSRDualCell{82.85}{82.78} & \MOTSRDualCell{88.50}{90.76} & \MOTSRDualCell{94.72}{95.11} & \MOTSRDualCell{88.25}{90.29} & \MOTSRDualCell{82.71}{84.51} & \MOTSRDualCell{81.91}{83.00} & \MOTSRDualCell{92.74}{92.31} & \MOTSRDualCell{71.16}{70.99} & \MOTSRDualCell{96.65}{96.65} & \MOTSRDualCell{96.36}{96.73} & \MOTSRDualCell{93.14}{94.01} & \MOTSRDualCell{93.55}{93.62} & \MOTSRDualCell{92.23}{91.27} & \MOTSRDualCell{69.09}{70.82} & \MOTSRDualCell{87.42}{88.06} \\
\rowcolor{gray!5}
\MOTSRMethodCell{TALL\textsuperscript{\textdagger}~\cite{xu2023tall}, ICCV 2023} & \MOTSRDualCell{63.25}{61.46} & \MOTSRDualCell{70.75}{72.04} & \MOTSRDualCell{77.04}{74.60} & \MOTSRDualCell{46.93}{43.88} & \MOTSRDualCell{52.87}{49.64} & \MOTSRDualCell{52.53}{50.02} & \MOTSRDualCell{78.16}{77.50} & \MOTSRDualCell{62.11}{58.99} & \MOTSRDualCell{83.63}{83.19} & \MOTSRDualCell{65.33}{67.13} & \MOTSRDualCell{70.98}{72.51} & \MOTSRDualCell{48.00}{46.81} & \MOTSRDualCell{60.50}{55.69} & \MOTSRDualCell{51.73}{46.03} & \MOTSRDualCell{63.13}{61.39} \\
\MOTSRMethodCell{MINTIME\textsuperscript{\textdagger}~\cite{10547206}, TIFS 2024} & \MOTSRDualCell{84.62}{86.88} & \MOTSRDualCell{86.20}{88.01} & \MOTSRDualCell{88.02}{89.41} & \MOTSRDualCell{90.07}{91.71} & \MOTSRDualCell{83.12}{84.07} & \MOTSRDualCell{82.99}{84.23} & \MOTSRDualCell{88.87}{90.16} & \MOTSRDualCell{78.47}{79.60} & \MOTSRDualCell{90.56}{91.68} & \MOTSRDualCell{94.65}{95.08} & \MOTSRDualCell{91.31}{92.33} & \MOTSRDualCell{87.99}{90.08} & \MOTSRDualCell{88.18}{90.16} & \MOTSRDualCell{88.43}{91.29} & \MOTSRDualCell{87.39}{88.91} \\
\rowcolor{gray!5}
\MOTSRMethodCell{AIGVDet\textsuperscript{\textdagger}~\cite{bai2024ai}, PRCV 2024} & \MOTSRDualCell{67.84}{79.52} & \MOTSRDualCell{71.86}{70.10} & \MOTSRDualCell{74.24}{73.03} & \MOTSRDualCell{51.46}{73.92} & \MOTSRDualCell{73.81}{85.34} & \MOTSRDualCell{70.72}{74.73} & \MOTSRDualCell{57.64}{64.44} & \MOTSRDualCell{71.00}{68.17} & \MOTSRDualCell{56.50}{59.90} & \MOTSRDualCell{94.95}{92.78} & \MOTSRDualCell{92.92}{90.60} & \MOTSRDualCell{72.41}{70.23} & \MOTSRDualCell{64.58}{74.92} & \MOTSRDualCell{67.00}{67.75} & \MOTSRDualCell{70.50}{74.67} \\
\MOTSRMethodCell{DeMamba\textsuperscript{\textdagger}~\cite{chen2024demamba}, arXiv 2024} & \MOTSRDualCell{97.50}{95.41} & \MOTSRDualCell{89.82}{98.60} & \MOTSRDualCell{97.67}{99.70} & \MOTSRDualCell{66.31}{59.10} & \MOTSRDualCell{75.37}{72.87} & \MOTSRDualCell{69.51}{55.39} & \MOTSRDualCell{96.38}{98.91} & \MOTSRDualCell{41.13}{79.11} & \MOTSRDualCell{85.79}{99.87} & \MOTSRDualCell{70.08}{99.51} & \MOTSRDualCell{34.32}{99.70} & \MOTSRDualCell{46.13}{48.89} & \MOTSRDualCell{98.19}{97.08} & \MOTSRDualCell{96.34}{76.98} & \MOTSRDualCell{76.04}{84.37} \\
\rowcolor{gray!5}
\MOTSRMethodCell{DeCoF\textsuperscript{\textdagger\textdagger}~\cite{Ma2024DetectingAV}, ICME 2025} & \MOTSRDualCell{91.69}{96.87} & \MOTSRDualCell{96.30}{98.69} & \MOTSRDualCell{97.18}{99.17} & \MOTSRDualCell{76.02}{90.22} & \MOTSRDualCell{70.40}{87.71} & \MOTSRDualCell{59.39}{81.53} & \MOTSRDualCell{93.77}{98.05} & \MOTSRDualCell{91.18}{95.49} & \MOTSRDualCell{98.68}{99.60} & \MOTSRDualCell{98.70}{99.54} & \MOTSRDualCell{98.43}{99.42} & \MOTSRDualCell{48.99}{77.89} & \MOTSRDualCell{86.75}{95.20} & \MOTSRDualCell{83.85}{92.20} & \MOTSRDualCell{85.10}{93.68} \\
\MOTSRMethodCell{NSG-VD\textsuperscript{\textdagger}~\cite{zhang2025NSGVD}, NeurIPS 2025} & \MOTSRDualCell{65.31}{74.71} & \MOTSRDualCell{49.64}{59.07} & \MOTSRDualCell{50.32}{61.21} & \MOTSRDualCell{62.49}{74.14} & \MOTSRDualCell{57.42}{67.80} & \MOTSRDualCell{55.39}{66.42} & \MOTSRDualCell{70.45}{79.27} & \MOTSRDualCell{59.14}{69.46} & \MOTSRDualCell{51.59}{59.74} & \MOTSRDualCell{51.86}{61.52} & \MOTSRDualCell{52.56}{63.72} & \MOTSRDualCell{56.84}{69.77} & \MOTSRDualCell{68.55}{76.69} & \MOTSRDualCell{67.21}{77.39} & \MOTSRDualCell{58.48}{68.64} \\
\rowcolor{gray!5}
\MOTSRMethodCell{ReStraV\textsuperscript{\textdagger}~\cite{interno2025aigenerated}, NeurIPS 2025} & \MOTSRDualCell{97.72}{98.33} & \MOTSRDualCell{\underline{99.93}}{\underline{99.93}} & \MOTSRDualCell{99.94}{\underline{99.94}} & \MOTSRDualCell{\textbf{99.21}}{\textbf{99.13}} & \MOTSRDualCell{\underline{95.70}}{\underline{96.93}} & \MOTSRDualCell{\underline{97.35}}{\textbf{97.97}} & \MOTSRDualCell{70.64}{73.98} & \MOTSRDualCell{96.04}{\underline{97.43}} & \MOTSRDualCell{96.99}{96.53} & \MOTSRDualCell{\textbf{100.00}}{\textbf{100.00}} & \MOTSRDualCell{99.71}{\underline{99.85}} & \MOTSRDualCell{77.14}{81.71} & \MOTSRDualCell{75.18}{82.05} & \MOTSRDualCell{63.45}{68.22} & \MOTSRDualCell{90.64}{92.29} \\
\MOTSRMethodCell{D3\textsuperscript{\textdagger}~\cite{Zheng_2025_ICCV}, ICCV 2025} & \MOTSRDualCell{94.09}{93.68} & \MOTSRDualCell{93.36}{92.24} & \MOTSRDualCell{96.22}{95.85} & \MOTSRDualCell{96.96}{96.93} & \MOTSRDualCell{89.37}{90.06} & \MOTSRDualCell{87.28}{88.68} & \MOTSRDualCell{96.17}{95.62} & \MOTSRDualCell{86.70}{87.38} & \MOTSRDualCell{96.74}{96.32} & \MOTSRDualCell{94.34}{93.77} & \MOTSRDualCell{95.02}{94.73} & \MOTSRDualCell{94.16}{92.49} & \MOTSRDualCell{95.78}{95.58} & \MOTSRDualCell{94.84}{93.76} & \MOTSRDualCell{93.64}{93.36} \\
\rowcolor{gray!5}
\MOTSRMethodCell{STALL\textsuperscript{\textdagger}~\cite{hayun2026stall}, CVPR 2026} & \MOTSRDualCell{83.60}{82.60} & \MOTSRDualCell{88.52}{86.62} & \MOTSRDualCell{88.72}{88.21} & \MOTSRDualCell{77.79}{78.79} & \MOTSRDualCell{86.39}{86.02} & \MOTSRDualCell{82.84}{84.00} & \MOTSRDualCell{85.35}{83.70} & \MOTSRDualCell{77.75}{77.64} & \MOTSRDualCell{75.54}{72.03} & \MOTSRDualCell{82.85}{82.14} & \MOTSRDualCell{88.20}{86.81} & \MOTSRDualCell{80.20}{81.79} & \MOTSRDualCell{78.02}{80.05} & \MOTSRDualCell{73.36}{72.46} & \MOTSRDualCell{82.08}{81.63} \\
\MOTSRMethodCell{STPAG\textsuperscript{\textdagger\textdagger}~\cite{Rai_2024_CVPR}, CVPRW 2024} & \MOTSRDualCell{81.54}{82.76} & \MOTSRDualCell{89.98}{91.43} & \MOTSRDualCell{91.27}{93.86} & \MOTSRDualCell{86.70}{88.65} & \MOTSRDualCell{82.21}{83.18} & \MOTSRDualCell{82.94}{83.55} & \MOTSRDualCell{92.81}{93.34} & \MOTSRDualCell{78.20}{79.72} & \MOTSRDualCell{93.87}{94.91} & \MOTSRDualCell{94.88}{95.77} & \MOTSRDualCell{94.19}{94.77} & \MOTSRDualCell{93.53}{94.47} & \MOTSRDualCell{86.37}{87.59} & \MOTSRDualCell{68.72}{74.07} & \MOTSRDualCell{86.94}{88.43} \\
\rowcolor{gray!5}
\MOTSRMethodCell{LGN-Net\textsuperscript{\textdagger}~\cite{ZHAO2025125581}, ESWA 2025} & \MOTSRDualCell{87.81}{87.56} & \MOTSRDualCell{93.22}{95.32} & \MOTSRDualCell{98.62}{98.76} & \MOTSRDualCell{97.06}{97.35} & \MOTSRDualCell{87.41}{87.85} & \MOTSRDualCell{87.43}{87.98} & \MOTSRDualCell{95.25}{95.43} & \MOTSRDualCell{89.10}{88.79} & \MOTSRDualCell{96.41}{96.74} & \MOTSRDualCell{96.67}{97.90} & \MOTSRDualCell{93.82}{95.07} & \MOTSRDualCell{96.29}{96.53} & \MOTSRDualCell{92.43}{92.68} & \MOTSRDualCell{89.58}{88.25} & \MOTSRDualCell{92.94}{93.30} \\
\MOTSRMethodCell{X-CLIP\textsuperscript{\textdagger}~\cite{ni2022expanding}, ECCV 2022} & \MOTSRDualCell{87.32}{86.10} & \MOTSRDualCell{87.56}{86.70} & \MOTSRDualCell{90.72}{90.93} & \MOTSRDualCell{89.67}{90.80} & \MOTSRDualCell{85.58}{84.06} & \MOTSRDualCell{83.55}{83.01} & \MOTSRDualCell{94.22}{93.59} & \MOTSRDualCell{79.45}{79.69} & \MOTSRDualCell{96.04}{95.56} & \MOTSRDualCell{97.44}{97.45} & \MOTSRDualCell{96.15}{95.79} & \MOTSRDualCell{95.68}{95.29} & \MOTSRDualCell{91.42}{90.71} & \MOTSRDualCell{77.63}{80.53} & \MOTSRDualCell{90.28}{89.38} \\
\rowcolor{gray!5}
\MOTSRMethodCell{TSC-Net\textsuperscript{\textdagger\textdagger}~\cite{shang2026temporal}, NeurIPS 2026} & \MOTSRDualCell{85.81}{85.64} & \MOTSRDualCell{97.87}{97.74} & \MOTSRDualCell{98.50}{98.91} & \MOTSRDualCell{90.33}{93.59} & \MOTSRDualCell{86.67}{87.30} & \MOTSRDualCell{90.74}{89.66} & \MOTSRDualCell{93.76}{94.70} & \MOTSRDualCell{83.53}{83.73} & \MOTSRDualCell{97.59}{98.46} & \MOTSRDualCell{99.67}{99.72} & \MOTSRDualCell{97.43}{97.75} & \MOTSRDualCell{96.17}{95.83} & \MOTSRDualCell{93.65}{93.35} & \MOTSRDualCell{91.56}{92.72} & \MOTSRDualCell{93.09}{93.51} \\
\MOTSRMethodCell{RIFT\textsuperscript{\textdagger}~\cite{anonymous2026rift}, ACM MM 2026} & \MOTSRDualCell{84.95}{85.67} & \MOTSRDualCell{99.76}{99.75} & \MOTSRDualCell{99.89}{99.88} & \MOTSRDualCell{40.77}{38.00} & \MOTSRDualCell{80.74}{83.50} & \MOTSRDualCell{\textbf{97.77}}{\underline{97.59}} & \MOTSRDualCell{89.53}{92.12} & \MOTSRDualCell{94.46}{94.06} & \MOTSRDualCell{99.81}{99.81} & \MOTSRDualCell{99.79}{99.80} & \MOTSRDualCell{99.79}{99.78} & \MOTSRDualCell{94.73}{95.10} & \MOTSRDualCell{84.46}{87.14} & \MOTSRDualCell{95.49}{\underline{95.93}} & \MOTSRDualCell{90.14}{90.58} \\
\midrule
\rowcolor{gray!25}
\MOTSRMethodCell{\textbf{MOTSR}} & \MOTSRDualCell{\underline{99.62}}{\textbf{99.58}} & \MOTSRDualCell{\textbf{99.96}}{\textbf{99.96}} & \MOTSRDualCell{\textbf{99.97}}{\textbf{99.97}} & \MOTSRDualCell{\underline{97.74}}{\underline{97.64}} & \MOTSRDualCell{\textbf{99.60}}{\textbf{99.52}} & \MOTSRDualCell{95.33}{95.57} & \MOTSRDualCell{\textbf{99.96}}{\textbf{99.96}} & \MOTSRDualCell{\textbf{99.83}}{\textbf{99.82}} & \MOTSRDualCell{\textbf{99.99}}{\textbf{99.99}} & \MOTSRDualCell{\underline{99.99}}{\underline{99.99}} & \MOTSRDualCell{\textbf{99.95}}{\textbf{99.95}} & \MOTSRDualCell{\textbf{97.41}}{\textbf{97.53}} & \MOTSRDualCell{\textbf{99.93}}{\textbf{99.93}} & \MOTSRDualCell{\textbf{99.55}}{\textbf{99.55}} & \MOTSRDualCell{\textbf{99.20}}{\textbf{99.21}} \\
\bottomrule
\end{tabular}
\end{adjustbox}
\end{table*}

\begin{table*}
\centering
\caption{Per-generator comparison on VideoPhy. Each cell reports AP (top) and AUC (bottom) (\%).}
\label{tab:appendix_videophy}
\small
\setlength{\tabcolsep}{2pt}
\renewcommand{\arraystretch}{1.10}
\begin{adjustbox}{max width=\textwidth}
\begin{tabular}{@{}>{\raggedright\arraybackslash}m{3.65cm}*{11}{>{\centering\arraybackslash}m{1.55cm}}@{}}
\toprule
\rowcolor{gray!25}
\textbf{Method} & \textbf{CVX} & \textbf{CVX-5B} & \textbf{DM} & \textbf{Gen-2} & \textbf{LaVie} & \textbf{OpenSora} & \textbf{Pika} & \textbf{SVD-T2I2V} & \textbf{VC2} & \textbf{ZS} & \textbf{Mean} \\
\midrule
\rowcolor{gray!5}
\MOTSRMethodCell{FID\textsuperscript{\textdagger}~\cite{NEURIPS2024_6dddcff5}, NeurIPS 2024} & \MOTSRDualCell{\underline{93.34}}{\underline{93.37}} & \MOTSRDualCell{91.41}{91.72} & \MOTSRDualCell{97.50}{97.62} & \MOTSRDualCell{98.35}{98.11} & \MOTSRDualCell{96.51}{96.03} & \MOTSRDualCell{87.90}{86.03} & \MOTSRDualCell{99.55}{99.59} & \MOTSRDualCell{95.66}{95.81} & \MOTSRDualCell{96.03}{95.68} & \MOTSRDualCell{90.60}{89.38} & \MOTSRDualCell{\underline{94.69}}{\underline{94.33}} \\
\MOTSRMethodCell{NPR\textsuperscript{\textdagger}~\cite{Tan_2024_CVPR}, CVPR 2024} & \MOTSRDualCell{81.37}{72.10} & \MOTSRDualCell{81.99}{73.60} & \MOTSRDualCell{\underline{99.86}}{\underline{99.70}} & \MOTSRDualCell{99.90}{99.80} & \MOTSRDualCell{63.72}{42.90} & \MOTSRDualCell{88.78}{83.50} & \MOTSRDualCell{99.91}{99.80} & \MOTSRDualCell{\underline{99.54}}{\underline{99.50}} & \MOTSRDualCell{60.21}{47.20} & \MOTSRDualCell{78.23}{52.90} & \MOTSRDualCell{85.35}{77.10} \\
\rowcolor{gray!5}
\MOTSRMethodCell{STIL\textsuperscript{\textdagger}~\cite{10.1145/3474085.3475508}, ACM MM 2021} & \MOTSRDualCell{66.43}{71.73} & \MOTSRDualCell{69.61}{73.94} & \MOTSRDualCell{65.31}{73.01} & \MOTSRDualCell{69.63}{80.75} & \MOTSRDualCell{63.68}{68.66} & \MOTSRDualCell{61.94}{63.42} & \MOTSRDualCell{97.07}{98.47} & \MOTSRDualCell{67.51}{77.82} & \MOTSRDualCell{67.54}{75.18} & \MOTSRDualCell{58.56}{55.85} & \MOTSRDualCell{68.73}{73.88} \\
\MOTSRMethodCell{FTCN\textsuperscript{\textdagger}~\cite{zheng2021exploring}, ICCV 2021} & \MOTSRDualCell{74.24}{80.91} & \MOTSRDualCell{74.83}{81.01} & \MOTSRDualCell{67.98}{70.20} & \MOTSRDualCell{93.99}{95.21} & \MOTSRDualCell{69.16}{72.88} & \MOTSRDualCell{66.95}{76.37} & \MOTSRDualCell{93.94}{95.90} & \MOTSRDualCell{82.81}{87.07} & \MOTSRDualCell{83.39}{86.53} & \MOTSRDualCell{75.64}{74.88} & \MOTSRDualCell{78.29}{82.10} \\
\rowcolor{gray!5}
\MOTSRMethodCell{TALL\textsuperscript{\textdagger}~\cite{xu2023tall}, ICCV 2023} & \MOTSRDualCell{39.59}{30.05} & \MOTSRDualCell{50.72}{46.36} & \MOTSRDualCell{62.36}{56.54} & \MOTSRDualCell{70.78}{64.80} & \MOTSRDualCell{40.40}{32.94} & \MOTSRDualCell{37.30}{24.82} & \MOTSRDualCell{62.69}{63.65} & \MOTSRDualCell{52.62}{45.40} & \MOTSRDualCell{52.66}{42.48} & \MOTSRDualCell{50.66}{39.44} & \MOTSRDualCell{51.98}{44.65} \\
\MOTSRMethodCell{MINTIME\textsuperscript{\textdagger}~\cite{10547206}, TIFS 2024} & \MOTSRDualCell{85.27}{85.08} & \MOTSRDualCell{85.96}{87.24} & \MOTSRDualCell{77.60}{82.06} & \MOTSRDualCell{84.12}{86.32} & \MOTSRDualCell{79.16}{76.29} & \MOTSRDualCell{90.64}{89.92} & \MOTSRDualCell{92.86}{93.61} & \MOTSRDualCell{79.01}{80.36} & \MOTSRDualCell{83.83}{85.09} & \MOTSRDualCell{86.34}{89.30} & \MOTSRDualCell{84.48}{85.53} \\
\rowcolor{gray!5}
\MOTSRMethodCell{AIGVDet\textsuperscript{\textdagger}~\cite{bai2024ai}, PRCV 2024} & \MOTSRDualCell{63.15}{78.13} & \MOTSRDualCell{58.95}{67.05} & \MOTSRDualCell{59.27}{68.40} & \MOTSRDualCell{61.55}{75.87} & \MOTSRDualCell{61.06}{71.25} & \MOTSRDualCell{59.07}{69.57} & \MOTSRDualCell{92.96}{97.83} & \MOTSRDualCell{53.73}{72.87} & \MOTSRDualCell{58.22}{81.36} & \MOTSRDualCell{63.11}{77.15} & \MOTSRDualCell{63.11}{75.95} \\
\MOTSRMethodCell{DeMamba\textsuperscript{\textdagger}~\cite{chen2024demamba}, arXiv 2024} & \MOTSRDualCell{22.10}{59.65} & \MOTSRDualCell{15.96}{61.44} & \MOTSRDualCell{72.52}{98.42} & \MOTSRDualCell{92.92}{99.64} & \MOTSRDualCell{50.00}{63.66} & \MOTSRDualCell{\underline{94.70}}{51.32} & \MOTSRDualCell{45.47}{99.19} & \MOTSRDualCell{91.59}{97.72} & \MOTSRDualCell{90.15}{63.57} & \MOTSRDualCell{73.64}{46.56} & \MOTSRDualCell{64.91}{74.12} \\
\rowcolor{gray!5}
\MOTSRMethodCell{DeCoF\textsuperscript{\textdagger\textdagger}~\cite{Ma2024DetectingAV}, ICME 2025} & \MOTSRDualCell{14.35}{53.29} & \MOTSRDualCell{17.10}{60.92} & \MOTSRDualCell{79.20}{96.21} & \MOTSRDualCell{88.81}{98.64} & \MOTSRDualCell{42.72}{82.43} & \MOTSRDualCell{19.92}{64.90} & \MOTSRDualCell{95.01}{99.10} & \MOTSRDualCell{59.68}{92.99} & \MOTSRDualCell{46.13}{84.98} & \MOTSRDualCell{21.59}{63.71} & \MOTSRDualCell{48.45}{79.72} \\
\MOTSRMethodCell{NSG-VD\textsuperscript{\textdagger}~\cite{zhang2025NSGVD}, NeurIPS 2025} & \MOTSRDualCell{53.77}{64.24} & \MOTSRDualCell{56.28}{68.41} & \MOTSRDualCell{55.59}{68.96} & \MOTSRDualCell{49.43}{58.81} & \MOTSRDualCell{58.79}{70.63} & \MOTSRDualCell{60.17}{72.21} & \MOTSRDualCell{50.04}{60.11} & \MOTSRDualCell{63.52}{75.83} & \MOTSRDualCell{58.63}{72.06} & \MOTSRDualCell{61.58}{72.76} & \MOTSRDualCell{56.78}{68.40} \\
\rowcolor{gray!5}
\MOTSRMethodCell{ReStraV\textsuperscript{\textdagger}~\cite{interno2025aigenerated}, NeurIPS 2025} & \MOTSRDualCell{72.57}{78.09} & \MOTSRDualCell{61.39}{65.21} & \MOTSRDualCell{99.09}{98.83} & \MOTSRDualCell{\underline{99.95}}{\underline{99.94}} & \MOTSRDualCell{\textbf{98.61}}{\textbf{98.91}} & \MOTSRDualCell{\textbf{99.57}}{\textbf{99.65}} & \MOTSRDualCell{\textbf{100.00}}{\textbf{100.00}} & \MOTSRDualCell{45.01}{41.02} & \MOTSRDualCell{\underline{99.42}}{\underline{99.44}} & \MOTSRDualCell{\textbf{98.55}}{\textbf{99.01}} & \MOTSRDualCell{87.42}{88.01} \\
\MOTSRMethodCell{D3\textsuperscript{\textdagger}~\cite{Zheng_2025_ICCV}, ICCV 2025} & \MOTSRDualCell{90.23}{90.05} & \MOTSRDualCell{\underline{93.94}}{\underline{93.51}} & \MOTSRDualCell{96.25}{95.56} & \MOTSRDualCell{94.88}{94.34} & \MOTSRDualCell{82.22}{84.26} & \MOTSRDualCell{92.38}{91.90} & \MOTSRDualCell{93.21}{92.02} & \MOTSRDualCell{95.60}{95.09} & \MOTSRDualCell{92.50}{91.68} & \MOTSRDualCell{92.52}{90.91} & \MOTSRDualCell{92.37}{91.93} \\
\rowcolor{gray!5}
\MOTSRMethodCell{STALL\textsuperscript{\textdagger}~\cite{hayun2026stall}, CVPR 2026} & \MOTSRDualCell{66.13}{66.11} & \MOTSRDualCell{64.49}{64.10} & \MOTSRDualCell{80.50}{77.64} & \MOTSRDualCell{85.55}{84.77} & \MOTSRDualCell{80.84}{78.09} & \MOTSRDualCell{74.70}{70.61} & \MOTSRDualCell{80.91}{76.71} & \MOTSRDualCell{74.96}{75.31} & \MOTSRDualCell{82.87}{79.88} & \MOTSRDualCell{74.40}{72.96} & \MOTSRDualCell{76.54}{74.62} \\
\MOTSRMethodCell{STPAG\textsuperscript{\textdagger\textdagger}~\cite{Rai_2024_CVPR}, CVPRW 2024} & \MOTSRDualCell{78.08}{79.84} & \MOTSRDualCell{75.36}{79.42} & \MOTSRDualCell{67.41}{72.07} & \MOTSRDualCell{87.23}{90.78} & \MOTSRDualCell{69.89}{68.23} & \MOTSRDualCell{74.25}{79.84} & \MOTSRDualCell{94.36}{95.05} & \MOTSRDualCell{69.37}{79.86} & \MOTSRDualCell{76.60}{82.10} & \MOTSRDualCell{69.60}{77.30} & \MOTSRDualCell{76.21}{80.45} \\
\rowcolor{gray!5}
\MOTSRMethodCell{LGN-Net\textsuperscript{\textdagger}~\cite{ZHAO2025125581}, ESWA 2025} & \MOTSRDualCell{86.28}{89.49} & \MOTSRDualCell{84.67}{87.85} & \MOTSRDualCell{75.06}{78.15} & \MOTSRDualCell{95.20}{96.84} & \MOTSRDualCell{80.59}{80.05} & \MOTSRDualCell{88.81}{91.72} & \MOTSRDualCell{95.94}{96.48} & \MOTSRDualCell{89.70}{93.15} & \MOTSRDualCell{87.69}{90.05} & \MOTSRDualCell{93.46}{93.58} & \MOTSRDualCell{87.74}{89.74} \\
\MOTSRMethodCell{X-CLIP\textsuperscript{\textdagger}~\cite{ni2022expanding}, ECCV 2022} & \MOTSRDualCell{87.35}{88.99} & \MOTSRDualCell{83.72}{84.84} & \MOTSRDualCell{75.54}{78.57} & \MOTSRDualCell{92.09}{93.35} & \MOTSRDualCell{79.52}{76.51} & \MOTSRDualCell{90.44}{\underline{92.68}} & \MOTSRDualCell{96.13}{96.22} & \MOTSRDualCell{85.26}{84.92} & \MOTSRDualCell{85.35}{86.27} & \MOTSRDualCell{88.88}{88.06} & \MOTSRDualCell{86.66}{86.88} \\
\rowcolor{gray!5}
\MOTSRMethodCell{TSC-Net\textsuperscript{\textdagger\textdagger}~\cite{shang2026temporal}, NeurIPS 2026} & \MOTSRDualCell{84.52}{84.30} & \MOTSRDualCell{83.31}{84.35} & \MOTSRDualCell{99.03}{99.02} & \MOTSRDualCell{99.05}{99.20} & \MOTSRDualCell{68.54}{66.54} & \MOTSRDualCell{77.94}{84.00} & \MOTSRDualCell{99.67}{99.68} & \MOTSRDualCell{91.97}{93.13} & \MOTSRDualCell{87.17}{90.42} & \MOTSRDualCell{91.88}{92.86} & \MOTSRDualCell{88.31}{89.35} \\
\MOTSRMethodCell{RIFT\textsuperscript{\textdagger}~\cite{anonymous2026rift}, ACM MM 2026} & \MOTSRDualCell{88.06}{90.48} & \MOTSRDualCell{82.46}{84.64} & \MOTSRDualCell{99.06}{99.12} & \MOTSRDualCell{99.82}{99.83} & \MOTSRDualCell{91.54}{91.23} & \MOTSRDualCell{89.09}{91.01} & \MOTSRDualCell{99.65}{99.63} & \MOTSRDualCell{92.81}{92.83} & \MOTSRDualCell{76.20}{81.48} & \MOTSRDualCell{91.28}{91.53} & \MOTSRDualCell{91.00}{92.18} \\
\midrule
\midrule
\rowcolor{gray!25}
\MOTSRMethodCell{\textbf{MOTSR}} & \MOTSRDualCell{\textbf{95.90}}{\textbf{96.53}} & \MOTSRDualCell{\textbf{94.84}}{\textbf{95.24}} & \MOTSRDualCell{\textbf{99.91}}{\textbf{99.91}} & \MOTSRDualCell{\textbf{100.00}}{\textbf{100.00}} & \MOTSRDualCell{\underline{98.50}}{\underline{98.47}} & \MOTSRDualCell{90.11}{92.48} & \MOTSRDualCell{\underline{99.99}}{\underline{99.99}} & \MOTSRDualCell{\textbf{99.93}}{\textbf{99.92}} & \MOTSRDualCell{\textbf{99.59}}{\textbf{99.59}} & \MOTSRDualCell{\underline{95.69}}{\underline{95.58}} & \MOTSRDualCell{\textbf{97.45}}{\textbf{97.77}} \\
\bottomrule
\end{tabular}
\end{adjustbox}
\end{table*}

\begin{table*}
\centering
\caption{Per-generator comparison on VidProM. Each cell reports AP (top) and AUC (bottom) (\%).}
\label{tab:appendix_vidprom}
\small
\setlength{\tabcolsep}{2.0pt}
\renewcommand{\arraystretch}{1.10}

\begin{adjustbox}{max width=0.8\textwidth}
\begin{tabular}{@{}
>{\raggedright\arraybackslash}m{4.00cm}
*{7}{>{\centering\arraybackslash}m{1.55cm}}
@{}}

\toprule
\rowcolor{gray!25}
\textbf{Method}
& \textbf{MS}
& \textbf{OpenSora}
& \textbf{Pika}
& \textbf{ST2V}
& \textbf{T2VZ}
& \textbf{VC2}
& \textbf{Mean} \\
\midrule

\rowcolor{gray!5}
\MOTSRMethodCell{FID\textsuperscript{\textdagger}~\cite{NEURIPS2024_6dddcff5}, NeurIPS 2024}
& \MOTSRDualCell{91.35}{89.86}
& \MOTSRDualCell{87.68}{87.36}
& \MOTSRDualCell{99.59}{99.62}
& \MOTSRDualCell{\underline{97.87}}{98.10}
& \MOTSRDualCell{68.51}{67.01}
& \MOTSRDualCell{85.92}{85.65}
& \MOTSRDualCell{88.49}{87.93} \\

\MOTSRMethodCell{NPR\textsuperscript{\textdagger}~\cite{Tan_2024_CVPR}, CVPR 2024}
& \MOTSRDualCell{87.04}{82.61}
& \MOTSRDualCell{89.85}{\textbf{98.56}}
& \MOTSRDualCell{\underline{99.98}}{99.84}
& \MOTSRDualCell{89.88}{\underline{98.92}}
& \MOTSRDualCell{88.93}{93.32}
& \MOTSRDualCell{70.79}{56.70}
& \MOTSRDualCell{87.75}{88.33} \\

\rowcolor{gray!5}
\MOTSRMethodCell{STIL\textsuperscript{\textdagger}~\cite{10.1145/3474085.3475508}, ACM MM 2021}
& \MOTSRDualCell{43.68}{41.05}
& \MOTSRDualCell{63.15}{72.01}
& \MOTSRDualCell{95.28}{97.42}
& \MOTSRDualCell{55.46}{67.12}
& \MOTSRDualCell{48.68}{47.66}
& \MOTSRDualCell{61.49}{67.98}
& \MOTSRDualCell{61.29}{65.54} \\

\MOTSRMethodCell{FTCN\textsuperscript{\textdagger}~\cite{zheng2021exploring}, ICCV 2021}
& \MOTSRDualCell{74.65}{70.98}
& \MOTSRDualCell{90.05}{90.76}
& \MOTSRDualCell{94.26}{95.23}
& \MOTSRDualCell{83.53}{87.81}
& \MOTSRDualCell{46.25}{50.70}
& \MOTSRDualCell{87.27}{88.43}
& \MOTSRDualCell{79.33}{80.65} \\

\rowcolor{gray!5}
\MOTSRMethodCell{TALL\textsuperscript{\textdagger}~\cite{xu2023tall}, ICCV 2023}
& \MOTSRDualCell{50.93}{45.29}
& \MOTSRDualCell{54.50}{56.39}
& \MOTSRDualCell{63.47}{66.91}
& \MOTSRDualCell{51.50}{50.31}
& \MOTSRDualCell{60.99}{57.80}
& \MOTSRDualCell{59.70}{53.48}
& \MOTSRDualCell{56.85}{55.03} \\

\MOTSRMethodCell{MINTIME\textsuperscript{\textdagger}~\cite{10547206}, TIFS 2024}
& \MOTSRDualCell{76.09}{79.40}
& \MOTSRDualCell{88.32}{88.99}
& \MOTSRDualCell{94.19}{94.81}
& \MOTSRDualCell{50.03}{54.21}
& \MOTSRDualCell{65.06}{70.92}
& \MOTSRDualCell{86.77}{88.96}
& \MOTSRDualCell{76.74}{79.55} \\

\rowcolor{gray!5}
\MOTSRMethodCell{AIGVDet\textsuperscript{\textdagger}~\cite{bai2024ai}, PRCV 2024}
& \MOTSRDualCell{63.33}{60.11}
& \MOTSRDualCell{62.12}{45.27}
& \MOTSRDualCell{66.07}{48.75}
& \MOTSRDualCell{55.46}{34.14}
& \MOTSRDualCell{63.49}{59.96}
& \MOTSRDualCell{52.15}{46.21}
& \MOTSRDualCell{60.44}{49.07} \\

\MOTSRMethodCell{DeMamba\textsuperscript{\textdagger}~\cite{chen2024demamba}, arXiv 2024}
& \MOTSRDualCell{\textbf{99.24}}{54.44}
& \MOTSRDualCell{48.00}{84.02}
& \MOTSRDualCell{86.95}{99.29}
& \MOTSRDualCell{33.94}{84.94}
& \MOTSRDualCell{\underline{98.47}}{76.34}
& \MOTSRDualCell{\underline{98.38}}{78.61}
& \MOTSRDualCell{77.50}{79.61} \\

\rowcolor{gray!5}
\MOTSRMethodCell{DeCoF\textsuperscript{\textdagger\textdagger}~\cite{Ma2024DetectingAV}, ICME 2025}
& \MOTSRDualCell{87.93}{89.18}
& \MOTSRDualCell{85.42}{86.98}
& \MOTSRDualCell{99.56}{99.56}
& \MOTSRDualCell{76.27}{80.14}
& \MOTSRDualCell{93.72}{93.85}
& \MOTSRDualCell{96.75}{\underline{96.94}}
& \MOTSRDualCell{\underline{90.11}}{\underline{90.77}} \\

\MOTSRMethodCell{NSG-VD\textsuperscript{\textdagger}~\cite{zhang2025NSGVD}, NeurIPS 2025}
& \MOTSRDualCell{65.69}{75.19}
& \MOTSRDualCell{55.29}{65.02}
& \MOTSRDualCell{51.55}{61.34}
& \MOTSRDualCell{58.52}{66.54}
& \MOTSRDualCell{96.44}{\underline{97.08}}
& \MOTSRDualCell{53.83}{61.06}
& \MOTSRDualCell{63.55}{71.04} \\

\rowcolor{gray!5}
\MOTSRMethodCell{ReStraV\textsuperscript{\textdagger}~\cite{interno2025aigenerated}, NeurIPS 2025}
& \MOTSRDualCell{\underline{96.99}}{\textbf{97.96}}
& \MOTSRDualCell{\underline{97.20}}{97.53}
& \MOTSRDualCell{99.85}{\underline{99.87}}
& \MOTSRDualCell{63.96}{68.44}
& \MOTSRDualCell{39.63}{28.60}
& \MOTSRDualCell{69.14}{73.79}
& \MOTSRDualCell{77.80}{77.70} \\

\MOTSRMethodCell{D3\textsuperscript{\textdagger}~\cite{Zheng_2025_ICCV}, ICCV 2025}
& \MOTSRDualCell{87.61}{87.21}
& \MOTSRDualCell{90.73}{91.29}
& \MOTSRDualCell{93.17}{92.24}
& \MOTSRDualCell{81.00}{79.74}
& \MOTSRDualCell{61.93}{56.31}
& \MOTSRDualCell{93.97}{92.77}
& \MOTSRDualCell{84.73}{83.26} \\

\rowcolor{gray!5}
\MOTSRMethodCell{STALL\textsuperscript{\textdagger}~\cite{hayun2026stall}, CVPR 2026}
& \MOTSRDualCell{87.04}{85.32}
& \MOTSRDualCell{81.46}{81.75}
& \MOTSRDualCell{82.92}{81.41}
& \MOTSRDualCell{77.45}{76.66}
& \MOTSRDualCell{70.73}{70.98}
& \MOTSRDualCell{83.06}{80.37}
& \MOTSRDualCell{80.44}{79.42} \\

\MOTSRMethodCell{STPAG\textsuperscript{\textdagger\textdagger}~\cite{Rai_2024_CVPR}, CVPRW 2024}
& \MOTSRDualCell{62.77}{66.73}
& \MOTSRDualCell{91.26}{90.91}
& \MOTSRDualCell{92.36}{93.37}
& \MOTSRDualCell{80.01}{86.13}
& \MOTSRDualCell{52.20}{57.08}
& \MOTSRDualCell{76.87}{80.35}
& \MOTSRDualCell{75.91}{79.10} \\

\rowcolor{gray!5}
\MOTSRMethodCell{LGN-Net\textsuperscript{\textdagger}~\cite{ZHAO2025125581}, ESWA 2025}
& \MOTSRDualCell{81.79}{78.77}
& \MOTSRDualCell{93.05}{93.43}
& \MOTSRDualCell{95.45}{96.14}
& \MOTSRDualCell{73.70}{79.34}
& \MOTSRDualCell{57.09}{63.27}
& \MOTSRDualCell{90.79}{90.45}
& \MOTSRDualCell{81.98}{83.57} \\

\MOTSRMethodCell{X-CLIP\textsuperscript{\textdagger}~\cite{ni2022expanding}, ECCV 2022}
& \MOTSRDualCell{82.24}{80.59}
& \MOTSRDualCell{93.47}{93.02}
& \MOTSRDualCell{95.80}{95.85}
& \MOTSRDualCell{86.42}{87.47}
& \MOTSRDualCell{70.92}{75.86}
& \MOTSRDualCell{91.60}{91.24}
& \MOTSRDualCell{88.05}{87.34} \\

\rowcolor{gray!5}
\MOTSRMethodCell{TSC-Net\textsuperscript{\textdagger\textdagger}~\cite{shang2026temporal}, NeurIPS 2026}
& \MOTSRDualCell{81.06}{82.72}
& \MOTSRDualCell{88.63}{87.15}
& \MOTSRDualCell{99.04}{99.12}
& \MOTSRDualCell{83.19}{85.15}
& \MOTSRDualCell{52.52}{59.41}
& \MOTSRDualCell{93.60}{94.88}
& \MOTSRDualCell{83.01}{84.74} \\

\MOTSRMethodCell{RIFT\textsuperscript{\textdagger}~\cite{anonymous2026rift}, ACM MM 2026}
& \MOTSRDualCell{56.50}{56.81}
& \MOTSRDualCell{96.52}{96.19}
& \MOTSRDualCell{99.28}{99.24}
& \MOTSRDualCell{92.38}{91.79}
& \MOTSRDualCell{51.70}{46.09}
& \MOTSRDualCell{90.12}{91.51}
& \MOTSRDualCell{81.08}{80.27} \\

\midrule
\rowcolor{gray!25}
\MOTSRMethodCell{\textbf{MOTSR}}
& \MOTSRDualCell{96.92}{\underline{96.95}}
& \MOTSRDualCell{\textbf{98.52}}{\underline{98.51}}
& \MOTSRDualCell{\textbf{99.99}}{\textbf{99.99}}
& \MOTSRDualCell{\textbf{99.72}}{\textbf{99.72}}
& \MOTSRDualCell{\textbf{99.61}}{\textbf{99.60}}
& \MOTSRDualCell{\textbf{99.78}}{\textbf{99.77}}
& \MOTSRDualCell{\textbf{99.09}}{\textbf{99.09}} \\

\bottomrule
\end{tabular}
\end{adjustbox}
\end{table*}

\begin{table*}
\centering
\caption{Per-generator comparison on GenVidBench. Each cell reports AP (top) and AUC (bottom) (\%).}
\label{tab:appendix_genvidbench}
\small
\setlength{\tabcolsep}{2.0pt}
\renewcommand{\arraystretch}{1.10}

\begin{adjustbox}{max width=0.8\textwidth}
\begin{tabular}{@{}
>{\raggedright\arraybackslash}m{4.00cm}
*{7}{>{\centering\arraybackslash}m{1.55cm}}
@{}}

\toprule
\rowcolor{gray!25}
\textbf{Method}
& \textbf{CogVideo}
& \textbf{SVD}
& \textbf{Sora}
& \textbf{Mora}
& \textbf{MuseV}
& \textbf{Kling}
& \textbf{Mean} \\
\midrule

\rowcolor{gray!5}
\MOTSRMethodCell{FID\textsuperscript{\textdagger}~\cite{NEURIPS2024_6dddcff5}, NeurIPS 2024}
& \MOTSRDualCell{73.10}{76.05}
& \MOTSRDualCell{55.95}{53.99}
& \MOTSRDualCell{80.06}{77.32}
& \MOTSRDualCell{49.13}{40.49}
& \MOTSRDualCell{57.29}{54.65}
& \MOTSRDualCell{77.29}{76.84}
& \MOTSRDualCell{65.47}{63.22} \\

\MOTSRMethodCell{NPR\textsuperscript{\textdagger}~\cite{Tan_2024_CVPR}, CVPR 2024}
& \MOTSRDualCell{77.88}{74.85}
& \MOTSRDualCell{72.85}{65.67}
& \MOTSRDualCell{82.56}{77.82}
& \MOTSRDualCell{82.13}{75.27}
& \MOTSRDualCell{80.27}{73.14}
& \MOTSRDualCell{90.58}{88.74}
& \MOTSRDualCell{81.05}{75.92} \\

\rowcolor{gray!5}
\MOTSRMethodCell{STIL\textsuperscript{\textdagger}~\cite{10.1145/3474085.3475508}, ACM MM 2021}
& \MOTSRDualCell{72.83}{74.90}
& \MOTSRDualCell{63.00}{57.78}
& \MOTSRDualCell{52.00}{57.09}
& \MOTSRDualCell{63.84}{61.02}
& \MOTSRDualCell{64.44}{60.22}
& \MOTSRDualCell{57.90}{65.07}
& \MOTSRDualCell{62.34}{62.68} \\

\MOTSRMethodCell{FTCN\textsuperscript{\textdagger}~\cite{zheng2021exploring}, ICCV 2021}
& \MOTSRDualCell{85.96}{90.15}
& \MOTSRDualCell{87.17}{90.87}
& \MOTSRDualCell{44.40}{38.91}
& \MOTSRDualCell{74.11}{77.56}
& \MOTSRDualCell{97.57}{\underline{97.98}}
& \MOTSRDualCell{74.50}{77.41}
& \MOTSRDualCell{77.29}{78.81} \\

\rowcolor{gray!5}
\MOTSRMethodCell{TALL\textsuperscript{\textdagger}~\cite{xu2023tall}, ICCV 2023}
& \MOTSRDualCell{55.08}{44.12}
& \MOTSRDualCell{59.38}{50.88}
& \MOTSRDualCell{51.64}{56.63}
& \MOTSRDualCell{55.66}{42.29}
& \MOTSRDualCell{58.78}{50.09}
& \MOTSRDualCell{57.61}{55.51}
& \MOTSRDualCell{56.36}{49.92} \\

\MOTSRMethodCell{MINTIME\textsuperscript{\textdagger}~\cite{10547206}, TIFS 2024}
& \MOTSRDualCell{85.70}{85.69}
& \MOTSRDualCell{75.72}{78.83}
& \MOTSRDualCell{76.62}{76.32}
& \MOTSRDualCell{69.53}{74.86}
& \MOTSRDualCell{91.05}{91.35}
& \MOTSRDualCell{88.57}{89.46}
& \MOTSRDualCell{81.20}{82.75} \\

\rowcolor{gray!5}
\MOTSRMethodCell{AIGVDet\textsuperscript{\textdagger}~\cite{bai2024ai}, PRCV 2024}
& \MOTSRDualCell{\textbf{97.79}}{\textbf{96.81}}
& \MOTSRDualCell{76.36}{69.85}
& \MOTSRDualCell{12.71}{80.80}
& \MOTSRDualCell{92.59}{87.77}
& \MOTSRDualCell{89.68}{84.87}
& \MOTSRDualCell{40.08}{86.02}
& \MOTSRDualCell{68.20}{84.35} \\

\MOTSRMethodCell{DeMamba\textsuperscript{\textdagger}~\cite{chen2024demamba}, arXiv 2024}
& \MOTSRDualCell{78.00}{77.58}
& \MOTSRDualCell{68.87}{64.87}
& \MOTSRDualCell{88.68}{87.27}
& \MOTSRDualCell{\underline{97.73}}{\underline{97.16}}
& \MOTSRDualCell{65.19}{62.69}
& \MOTSRDualCell{72.26}{63.77}
& \MOTSRDualCell{78.46}{75.56} \\

\rowcolor{gray!5}
\MOTSRMethodCell{DeCoF\textsuperscript{\textdagger\textdagger}~\cite{Ma2024DetectingAV}, ICME 2025}
& \MOTSRDualCell{87.71}{87.45}
& \MOTSRDualCell{69.93}{70.95}
& \MOTSRDualCell{91.56}{91.67}
& \MOTSRDualCell{96.50}{96.57}
& \MOTSRDualCell{78.56}{78.09}
& \MOTSRDualCell{89.26}{88.45}
& \MOTSRDualCell{85.59}{85.53} \\

\MOTSRMethodCell{NSG-VD\textsuperscript{\textdagger}~\cite{zhang2025NSGVD}, NeurIPS 2025}
& \MOTSRDualCell{64.76}{76.16}
& \MOTSRDualCell{61.60}{71.62}
& \MOTSRDualCell{53.78}{71.79}
& \MOTSRDualCell{63.01}{72.50}
& \MOTSRDualCell{52.28}{62.13}
& \MOTSRDualCell{53.44}{66.48}
& \MOTSRDualCell{58.15}{70.11} \\

\rowcolor{gray!5}
\MOTSRMethodCell{ReStraV\textsuperscript{\textdagger}~\cite{interno2025aigenerated}, NeurIPS 2025}
& \MOTSRDualCell{70.20}{70.01}
& \MOTSRDualCell{62.58}{65.31}
& \MOTSRDualCell{\underline{98.97}}{\underline{98.85}}
& \MOTSRDualCell{61.81}{67.04}
& \MOTSRDualCell{95.17}{94.95}
& \MOTSRDualCell{\textbf{99.26}}{\textbf{99.26}}
& \MOTSRDualCell{81.33}{82.57} \\

\MOTSRMethodCell{D3\textsuperscript{\textdagger}~\cite{Zheng_2025_ICCV}, ICCV 2025}
& \MOTSRDualCell{\underline{94.28}}{\underline{94.08}}
& \MOTSRDualCell{91.57}{92.68}
& \MOTSRDualCell{83.84}{86.97}
& \MOTSRDualCell{93.88}{95.13}
& \MOTSRDualCell{89.33}{90.05}
& \MOTSRDualCell{93.40}{94.54}
& \MOTSRDualCell{\underline{91.05}}{\underline{92.24}} \\

\rowcolor{gray!5}
\MOTSRMethodCell{STALL\textsuperscript{\textdagger}~\cite{hayun2026stall}, CVPR 2026}
& \MOTSRDualCell{75.80}{73.97}
& \MOTSRDualCell{57.48}{58.92}
& \MOTSRDualCell{73.66}{72.05}
& \MOTSRDualCell{85.33}{84.20}
& \MOTSRDualCell{65.02}{66.65}
& \MOTSRDualCell{78.64}{79.11}
& \MOTSRDualCell{72.66}{72.48} \\

\MOTSRMethodCell{STPAG\textsuperscript{\textdagger\textdagger}~\cite{Rai_2024_CVPR}, CVPRW 2024}
& \MOTSRDualCell{85.97}{83.32}
& \MOTSRDualCell{91.25}{91.06}
& \MOTSRDualCell{50.80}{49.40}
& \MOTSRDualCell{75.52}{80.21}
& \MOTSRDualCell{94.85}{94.47}
& \MOTSRDualCell{79.68}{81.71}
& \MOTSRDualCell{79.68}{80.03} \\

\rowcolor{gray!5}
\MOTSRMethodCell{LGN-Net\textsuperscript{\textdagger}~\cite{ZHAO2025125581}, ESWA 2025}
& \MOTSRDualCell{92.25}{91.46}
& \MOTSRDualCell{\textbf{96.26}}{\textbf{96.71}}
& \MOTSRDualCell{55.16}{53.52}
& \MOTSRDualCell{93.92}{94.04}
& \MOTSRDualCell{\textbf{98.10}}{97.95}
& \MOTSRDualCell{86.91}{87.06}
& \MOTSRDualCell{87.10}{86.79} \\

\MOTSRMethodCell{X-CLIP\textsuperscript{\textdagger}~\cite{ni2022expanding}, ECCV 2022}
& \MOTSRDualCell{88.25}{89.76}
& \MOTSRDualCell{91.58}{92.47}
& \MOTSRDualCell{63.93}{62.78}
& \MOTSRDualCell{77.27}{77.33}
& \MOTSRDualCell{96.72}{96.91}
& \MOTSRDualCell{83.67}{82.59}
& \MOTSRDualCell{83.57}{83.64} \\

\rowcolor{gray!5}
\MOTSRMethodCell{TSC-Net\textsuperscript{\textdagger\textdagger}~\cite{shang2026temporal}, NeurIPS 2026}
& \MOTSRDualCell{73.32}{78.02}
& \MOTSRDualCell{\underline{93.32}}{\underline{94.72}}
& \MOTSRDualCell{87.81}{84.58}
& \MOTSRDualCell{92.65}{93.65}
& \MOTSRDualCell{97.54}{\textbf{98.09}}
& \MOTSRDualCell{98.28}{97.53}
& \MOTSRDualCell{90.49}{91.10} \\

\MOTSRMethodCell{RIFT\textsuperscript{\textdagger}~\cite{anonymous2026rift}, ACM MM 2026}
& \MOTSRDualCell{93.96}{94.73}
& \MOTSRDualCell{47.16}{49.62}
& \MOTSRDualCell{96.80}{96.04}
& \MOTSRDualCell{89.13}{89.85}
& \MOTSRDualCell{56.50}{67.56}
& \MOTSRDualCell{98.91}{99.00}
& \MOTSRDualCell{80.41}{82.80} \\

\midrule
\rowcolor{gray!25}
\MOTSRMethodCell{\textbf{MOTSR}}
& \MOTSRDualCell{93.57}{93.22}
& \MOTSRDualCell{92.82}{92.78}
& \MOTSRDualCell{\textbf{100.00}}{\textbf{100.00}}
& \MOTSRDualCell{\textbf{99.21}}{\textbf{99.13}}
& \MOTSRDualCell{\underline{97.63}}{97.53}
& \MOTSRDualCell{\underline{99.12}}{\underline{99.14}}
& \MOTSRDualCell{\textbf{97.06}}{\textbf{96.97}} \\

\bottomrule
\end{tabular}
\end{adjustbox}
\end{table*}

\subsection{Per-Generator Performance Analysis}
To further investigate the cross-generator generalization capability of MOTSR, we provide detailed per-generator comparisons against competing methods across five benchmarks in Tables~\ref{tab:appendix_genvideo}--\ref{tab:appendix_genvidbench}. Unlike aggregate evaluations, these results reveal the detection performance on individual video generators, providing a more comprehensive assessment of generalization diverse video generators.

\noindent\textbf{GenVideo.} As shown in Table~\ref{tab:appendix_genvideo}, MOTSR achieves an average AP of 98.90\% and AUC of 98.85\%, outperforming all competing methods. It achieves the highest AP on nine of the ten generator subsets and the highest AUC on eight. Notably, MOTSR obtains perfect AP and AUC on MoonValley and Sora, while achieving 99.95\% on both metrics for Gen2 and Crafter. Even on relatively challenging subsets such as HotShot and LaVie, its AP and AUC remain above 97\%, demonstrating consistently strong detection performance across different video generators.

\noindent\textbf{EvalCrafter.} Table~\ref{tab:appendix_evalcrafter} presents the results across 14 generator subsets. MOTSR achieves the highest average AP and AUC of 99.20\% and 99.21\%, respectively. It attains near-perfect performance on several generators, including Gen2, Gen2-D, Mix-SR, MoonValley, and VC, with both AP and AUC exceeding 99.9\%. Furthermore, MOTSR maintains AP and AUC above 95\% across all subsets, including the more challenging LaVie-I and Show-1. 
These results further highlight the strong cross-generator generalization capability of MOTSR, while revealing modest differences in detection difficulty among individual generators.

\noindent\textbf{VideoPhy.} As reported in Table~\ref{tab:appendix_videophy}, MOTSR achieves an average AP of 97.45\% and AUC of 97.77\%, ranking first among all compared methods. It achieves the highest AP and AUC on six of the ten generator subsets, including CogVideoX, CogVideoX-5B, Dream Machine, Gen-2, SVD-T2I2V, and VideoCrafter2. Notably, MOTSR achieves perfect detection on Gen-2 and near-perfect performance on Dream Machine, Pika, and SVD-T2I2V. 
Although relatively lower performance is observed on OpenSora, MOTSR still achieves 90.11\% AP and 92.48\% AUC. 
These results highlight its strong cross-generator generalization capability, while revealing variations in detection difficulty across different video generation architectures.

\noindent\textbf{VidProM.} Table~\ref{tab:appendix_vidprom} shows that MOTSR achieves an average AP and AUC of 99.09\%, outperforming competing methods. It delivers near-perfect detection on Pika, ST2V, T2VZ, and VideoCrafter2, with both metrics exceeding 99.6\%. MOTSR also achieves 98.52\% AP and 98.51\% AUC on OpenSora. While its performance on ModelScope is comparatively lower, it still maintains AP and AUC above 96.9\%. These results further demonstrate the effectiveness of MOTSR across diverse video generation pipelines.

\noindent\textbf{GenVidBench.} As shown in Table~\ref{tab:appendix_genvidbench}, MOTSR achieves an average AP of 97.06\% and AUC of 96.97\%. It achieves perfect detection on Sora and the highest AP and AUC on Mora, reaching 99.21\% and 99.13\%, respectively. Strong performance is also observed on MuseV and Kling, with both metrics exceeding 97.5\%. In comparison, CogVideo and SVD remain relatively challenging, with AP/AUC of 93.57\%/93.22\% and 92.82\%/92.78\%, respectively. These results indicate that although detection difficulty varies across generators, MOTSR maintains strong discriminative capability on this challenging benchmark.

Overall, the per-generator results consistently demonstrate the strong cross-generator generalization capability of MOTSR, achieving competitive or superior performance across diverse video generation sources while maintaining high average AP and AUC on all five benchmarks.

\begin{table*}
	\centering
	\caption{Temporal order sensitivity of the spatial (S) and temporal (T) branches and their fused MOTSR predictions. All three outputs are obtained from the same jointly trained MOTSR. Each cell reports AP/AUC/ACC (\%), macro-averaged over generator subsets within each benchmark. Random Shuffle is averaged across three deterministic shuffles.
	}
	\label{tab:temporal_order_sensitivity}
	\resizebox{\textwidth}{!}{%
		\begin{tabular}{llccccc}
			\toprule
			Branch & Temporal Order & GenVideo & EvalCrafter & VideoPhy & VidProM & GenVidBench \\
			\midrule
			\multirow{5}{*}{\textbf{Spatial (S)}} & Original & 97.11/97.15/87.54 & 97.89/97.92/90.07 & 95.65/95.76/83.38 & 95.62/95.63/85.08 & 95.26/95.55/82.68 \\
			& Reverse & 97.11/97.15/87.54 & 97.89/97.92/90.07 & 95.65/95.76/83.38 & 95.62/95.63/85.08 & 95.26/95.55/82.68 \\
			& Random Shuffle & 97.11/97.15/87.54 & 97.89/97.92/90.07 & 95.65/95.76/83.38 & 95.62/95.63/85.08 & 95.26/95.55/82.68 \\
			& Cyclic Shift & 97.11/97.15/87.54 & 97.89/97.92/90.07 & 95.65/95.76/83.38 & 95.62/95.63/85.08 & 95.26/95.55/82.68 \\
			& Adjacent Swap & 97.11/97.15/87.54 & 97.89/97.92/90.07 & 95.65/95.76/83.38 & 95.62/95.63/85.08 & 95.26/95.55/82.68 \\
			\midrule
			\multirow{5}{*}{\textbf{Temporal (T)}} & Original & 97.56/97.37/91.45 & 98.14/98.00/93.26 & 94.65/94.95/83.55 & 98.17/98.11/92.36 & 93.94/93.28/83.23 \\
			& Reverse & 97.69/97.46/91.54 & 98.24/98.10/93.34 & 94.66/95.04/83.20 & 98.19/98.11/92.25 & 93.63/92.84/82.23 \\
			& Random Shuffle & 97.54/97.32/91.54 & 98.13/97.98/93.17 & 94.58/94.91/83.36 & 98.15/98.10/92.36 & 93.81/93.11/83.01 \\
			& Cyclic Shift & 97.62/97.37/91.56 & 98.14/97.98/93.20 & 94.63/94.99/83.27 & 98.19/98.11/92.40 & 93.93/93.20/83.20 \\
			& Adjacent Swap & 97.47/97.29/91.41 & 98.11/97.96/93.13 & 94.69/94.96/83.39 & 98.13/98.09/92.41 & 93.80/93.11/82.67 \\
			\midrule
			\multirow{5}{*}{\textbf{MOTSR}} & Original & 98.90/98.85/92.49 & 99.20/99.21/94.08 & 97.44/97.77/84.22 & 99.09/99.09/92.85 & 97.06/96.97/85.03 \\
			& Reverse & 98.95/98.90/92.24 & 99.23/99.25/94.18 & 97.46/97.78/84.21 & 99.14/99.14/92.73 & 96.99/96.88/83.60 \\
			& Random Shuffle & 98.90/98.84/92.36 & 99.21/99.20/94.14 & 97.45/97.79/84.42 & 99.09/99.09/92.89 & 96.99/96.89/84.71 \\
			& Cyclic Shift & 98.91/98.86/92.51 & 99.20/99.20/94.20 & 97.43/97.76/84.41 & 99.09/99.09/92.95 & 97.02/96.91/84.99 \\
			& Adjacent Swap & 98.88/98.83/92.21 & 99.20/99.19/94.21 & 97.47/97.80/84.35 & 99.08/99.08/92.96 & 96.98/96.86/84.84 \\
			\bottomrule
	\end{tabular}}
\end{table*}

\subsection{Temporal Order Sensitivity Analysis}
To investigate the sensitivity of MOTSR to temporal ordering, we evaluate five frame-order configurations: original, reversal, random shuffling, cyclic shifting, and adjacent-frame swapping. These configurations preserve the same eight frames while altering their temporal arrangement. We separately evaluate the spatial (S), temporal (T), and fused MOTSR predictions from the same jointly trained model, as reported in Table~\ref{tab:temporal_order_sensitivity}.

The spatial branch yields identical AP, AUC, and ACC across all configurations, as its video-level representation is obtained through order-invariant temporal mean and standard deviation pooling. 
In contrast, the temporal branch exhibits measurable but limited sensitivity to frame reordering. 
For instance, reversing the frame order on GenVidBench reduces its AUC from 93.28\% to 92.84\% and ACC from 83.23\% to 82.23\%. 
Despite these changes, the fused MOTSR maintains largely stable detection performance across all five benchmarks. 
Under random shuffling, its AP and AUC remain above 96.89\% on GenVidBench and 97.45\% on the other four benchmarks. 
The most pronounced ACC reduction occurs under reversal on GenVidBench, decreasing from 85.03\% to 83.60\%, while AUC decreases by only 0.09\%. 
Overall, these results demonstrate that MOTSR maintains stable detection performance under frame-order perturbations, while its temporal branch exhibits measurable sensitivity to frame reordering.

\begin{table}
	\centering
	\caption{Performance of the temporal (T) and spatial (S) branches within the jointly trained MOTSR.	Results are macro-averaged across five benchmarks.
	}
	\label{tab:branch_performance}
	\resizebox{0.8\columnwidth}{!}{%
		\begin{tabular}{lccc}
			\toprule
			Prediction & AP (\%) & AUC (\%) & ACC (\%) \\
			\midrule
			Temporal (T) & 96.49 & 96.34 & 88.78 \\
			Spatial (S)  & 96.31 & 96.40 & 85.75 \\
			\textbf{MOTSR (T+S)}
			& \textbf{98.34} & \textbf{98.38} & \textbf{89.73} \\
			\bottomrule
	\end{tabular}}
\end{table}

\begin{table*}
	\centering
	\caption{Complementary error analysis of the temporal (T) and spatial (S) branches within the jointly trained MOTSR. ``T correct, S wrong'' denotes correct temporal predictions and incorrect spatial predictions, while ``T wrong, S correct'' denotes the opposite. ``T wrong, F correct'' and ``S wrong, F correct'' indicate cases where the fused classifier (F) corrects the corresponding branch's erroneous prediction. All values are percentages, macro-averaged over generator subsets within each benchmark. Decisions use a threshold of 0.5.}
	\label{tab:complementary_error}
	\resizebox{0.7\textwidth}{!}{%
		\begin{tabular}{lccccccc}
			\toprule
			\multirow{2}{*}{Benchmark}
			& T correct & T correct & T wrong & T wrong
			& T wrong & S wrong
			& \multirow{2}{*}{Fused ACC} \\
			& S correct & S wrong & S correct & S wrong
			& F correct & F correct & \\
			\midrule
			GenVideo
			& 82.59 & 8.86 & 4.94 & 3.61 & 2.01 & 7.87 & 92.48 \\
			EvalCrafter
			& 85.96 & 7.29 & 4.11 & 2.64 & 1.54 & 6.57 & 94.08 \\
			VideoPhy
			& 75.37 & 8.19 & 8.01 & 8.43 & 2.07 & 6.73 & 84.18 \\
			VidProM
			& 80.77 & 11.60 & 4.31 & 3.33 & 1.79 & 10.29 & 92.85 \\
			GenVidBench
			& 73.54 & 9.69 & 9.14 & 7.63 & 3.15 & 8.37 & 85.05 \\
			\midrule
			\textbf{Mean}
			& \textbf{79.65}
			& \textbf{9.13}
			& \textbf{6.10}
			& \textbf{5.13}
			& \textbf{2.11}
			& \textbf{7.97}
			& \textbf{89.73} \\
			\bottomrule
	\end{tabular}}
\end{table*}

\subsection{Complementary Error Analysis}
We investigate the complementary predictions of the temporal (T) and spatial (S) branches within the jointly trained MOTSR.
As shown in Table~\ref{tab:branch_performance}, the fused classifier achieves average AP, AUC, and ACC scores of 98.34\%, 98.38\%, and 89.73\%, respectively, consistently outperforming either individual branch. 
Table~\ref{tab:complementary_error} further shows that the temporal branch correctly classifies 9.13\% of samples misclassified by the spatial branch, while the spatial branch correctly classifies 6.10\% of samples misclassified by the temporal branch. 
Among the latter cases, fusion produces correct predictions for 2.11\% of samples, while 1.16\% of originally correct temporal predictions become incorrect after fusion. 
Overall, fusion improves ACC by 0.95\% and 3.98\% over the temporal and spatial branches, respectively. 
These results demonstrate that combining temporal dynamics and spatial residuals improves both ranking-based detection performance and classification accuracy.

\subsection{Feature Distribution Visualization}

To qualitatively assess the discriminative capability of MOTSR, we visualize the learned video-level representations using t-SNE across 46 generator subsets from five benchmarks, as shown in Figs.~\ref{fig:tsne_genvideo}--\ref{fig:tsne_genvidbench}. 
Specifically, we concatenate the 256-dimensional temporal and spatial representations extracted before their respective
classification heads and project the resulting 512-dimensional features into a two-dimensional space. 
For each subset, we
randomly select up to 1,000 real and 1,000 AI-generated videos.
Overall, the visualizations reveal distinguishable feature distributions between real and AI-generated videos across diverse generation sources. 
While most subsets exhibit clear class-level separation, varying degrees of overlap are observed for certain generators, reflecting differences in the projected feature distributions.

\noindent\textbf{GenVideo.}
As shown in Fig.~\ref{fig:tsne_genvideo}, MOTSR produces clearly distinguishable feature distributions across most generator subsets. 
In particular, Crafter, Gen2, ModelScope, MoonValley, and MorphStudio exhibit well-separated real and AI-generated clusters, with relatively limited overlap between the two classes. 
Sora also demonstrates a distinct separation pattern. In contrast, HotShot, LaVie, Show-1, and WildScrape exhibit more scattered samples near the class boundaries, resulting in greater inter-class overlap.
Nevertheless, the dominant class distributions remain visually distinguishable across these subsets, indicating that MOTSR captures discriminative feature structures across diverse video generation sources. 
These observations further highlight its ability to maintain distinguishable class-level distributions despite variations in feature separability and overlap among individual generators.

\noindent\textbf{EvalCrafter.}
Fig.~\ref{fig:tsne_evalcrafter} presents the feature distributions across 14 generator subsets of EvalCrafter. 
Clear class separation is observed on most subsets, particularly Gen2, Gen2-D, MoonValley, Pika, and Pika-V1, where real and AI-generated videos form largely distinct clusters. 
Similar separation patterns are observed on Mix-SR, ModelScope, and VideoCrafter. 
In comparison, LaVie-Interpolation exhibits more substantial inter-class overlap, while HS-XL and Show-1 contain scattered samples between the two dominant distributions. 
These observations indicate that MOTSR learns discriminative representations across a broad range of video generators, although the degree of feature separability varies among individual subsets.
The greater overlap on certain generator subsets reflects variations in the projected feature distributions, while the clear class-level structures observed on most generators highlight the discriminative capability of MOTSR.

\noindent\textbf{VideoPhy.}
As illustrated in Fig.~\ref{fig:tsne_videophy}, MOTSR exhibits clear class separation on several generator subsets, including Dream Machine, Gen2, Pika, SVD, and VideoCrafter2. 
CogVideoX-5B also demonstrates largely distinguishable distributions, although some samples appear near the class boundaries. 
In comparison, LaVie, OpenSora, and CogVideoX exhibit more pronounced inter-class overlap, with scattered samples distributed
between the two dominant clusters. 
ZeroScope presents a different distribution pattern, with the two classes occupying largely distinct regions despite partial overlap. 
Overall, these results reveal generator-dependent variations in class separability while demonstrating the discriminative capability of MOTSR.

\noindent\textbf{VidProM.}
Fig.~\ref{fig:tsne_vidprom} shows that MOTSR learns largely separated feature distributions across most VidProM generator subsets. 
Particularly clear separation is observed on Pika, where real and AI-generated videos form two distinct clusters with minimal overlap.
OpenSora, T2VZ, and VideoCrafter2 also exhibit pronounced separation trends, although several samples are distributed near the class boundaries. 
In contrast, ModelScope shows more dispersed features and greater inter-class overlap, while ST2V contains intermixed samples between the two dominant distributions. 
These patterns suggest that MOTSR captures discriminative feature structures across different generation sources, despite variations in cluster compactness and class separability among individual subsets.

\noindent\textbf{GenVidBench.}
As shown in Fig.~\ref{fig:tsne_genvidbench}, MOTSR produces distinctly separated real and AI-generated clusters on Sora, with a clear gap between the two distributions. 
Kling also exhibits substantial class separation, while Mora displays distinguishable dominant clusters with some overlapping samples near their boundaries. 
In comparison, CogVideo, MuseV, and SVD exhibit more dispersed feature distributions and greater inter-class overlap, particularly in the transition regions between the two classes. 
Nevertheless, the dominant class-level structures remain visually identifiable across these subsets. 
These observations complement the quantitative evaluations by illustrating both the discriminative characteristics of MOTSR representations and the variability in feature separability across different generators.

\captionsetup[subfigure]{
	font=footnotesize,
	labelfont=normalfont,
	justification=centering,
	singlelinecheck=true,
	skip=2pt
}

\newcommand{\TSNEsubfig}[3]{%
	\begin{subfigure}[t]{0.245\textwidth}
		\centering
		\includegraphics[width=0.98\linewidth]{Figures/#1/#2.png}
		\caption{#3}
	\end{subfigure}%
}

\begin{figure*}[p]
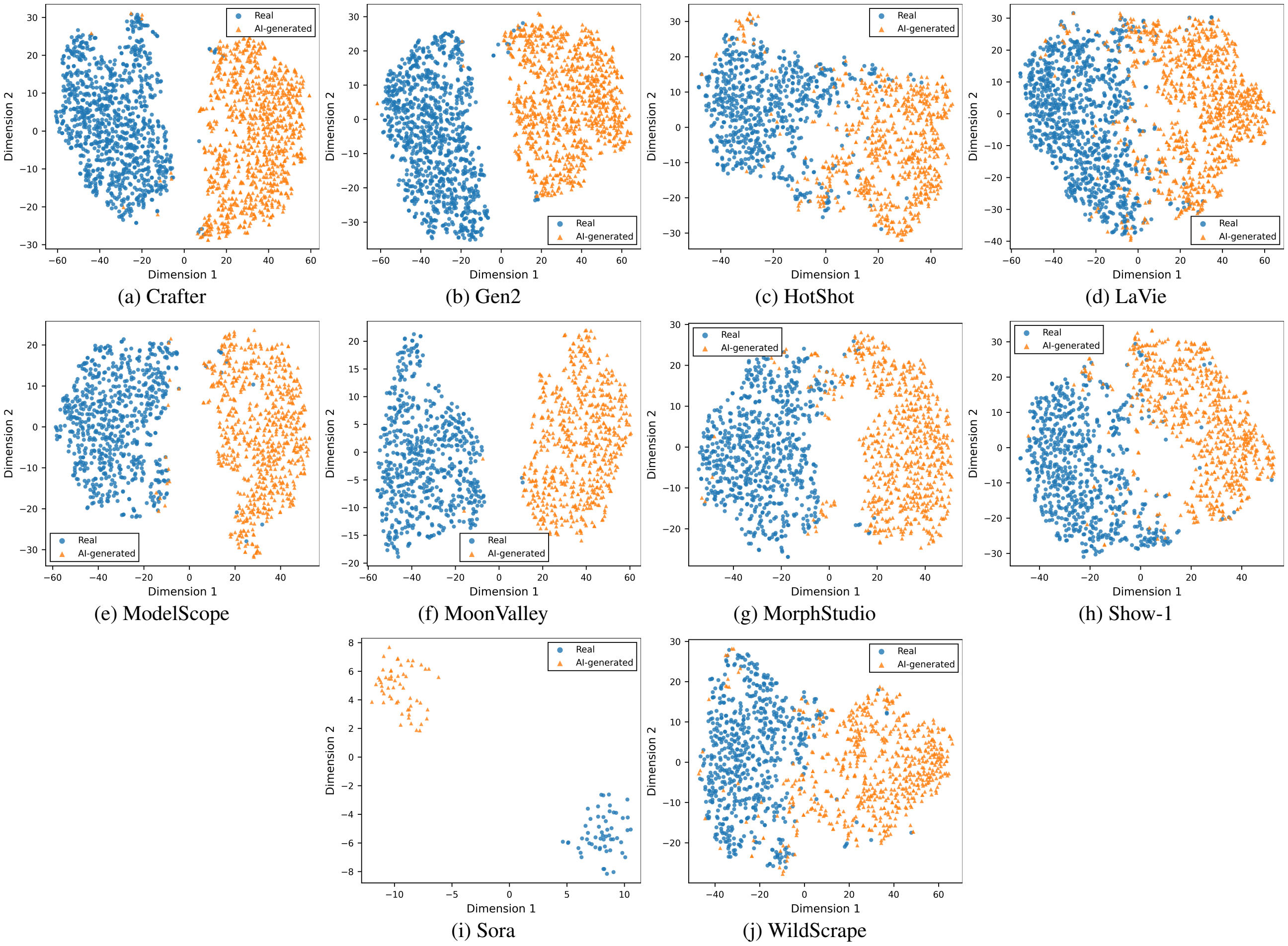

	\centering
	\TSNEsubfig{GenVideo}{Crafter}{Crafter}%
	\TSNEsubfig{GenVideo}{Gen2}{Gen2}%
	\TSNEsubfig{GenVideo}{HotShot}{HotShot}%
	\TSNEsubfig{GenVideo}{Lavie}{LaVie}%
	
	\par\smallskip
	\TSNEsubfig{GenVideo}{ModelScope}{ModelScope}%
	\TSNEsubfig{GenVideo}{MoonValley}{MoonValley}%
	\TSNEsubfig{GenVideo}{MorphStudio}{MorphStudio}%
	\TSNEsubfig{GenVideo}{Show_1}{Show-1}%
	
	\par\smallskip
	\TSNEsubfig{GenVideo}{Sora}{Sora}%
	\TSNEsubfig{GenVideo}{WildScrape}{WildScrape}%
	
	\caption{t-SNE visualization of MOTSR representations across 10 generator subsets of GenVideo. Blue circles and orange triangles denote real and AI-generated videos, respectively.}
	\label{fig:tsne_genvideo}
\end{figure*}

\begin{figure*}[p]
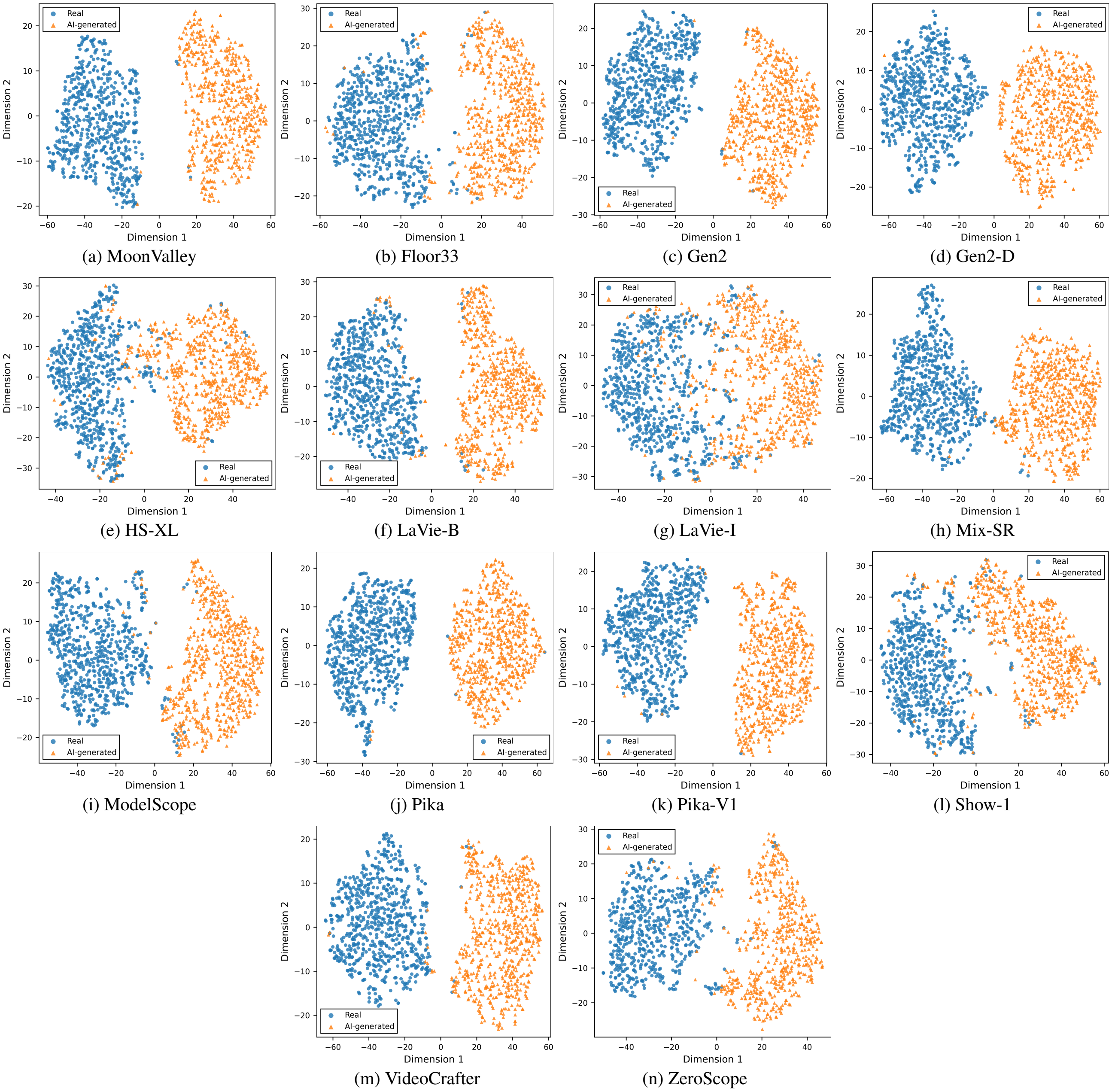

	\centering
	\TSNEsubfig{EvalCrafter}{MoonValley}{MoonValley}%
	\TSNEsubfig{EvalCrafter}{floor33}{Floor33}%
	\TSNEsubfig{EvalCrafter}{gen2}{Gen2}%
	\TSNEsubfig{EvalCrafter}{gen2_december}{Gen2-D}%
	
	\par\smallskip
	\TSNEsubfig{EvalCrafter}{hotshot}{HS-XL}%
	\TSNEsubfig{EvalCrafter}{lavie-base}{LaVie-B}%
	\TSNEsubfig{EvalCrafter}{lavie-interpolation}{LaVie-I}%
	\TSNEsubfig{EvalCrafter}{mix-sr}{Mix-SR}%
	
	\par\smallskip
	\TSNEsubfig{EvalCrafter}{modelscope}{ModelScope}%
	\TSNEsubfig{EvalCrafter}{pika}{Pika}%
	\TSNEsubfig{EvalCrafter}{pika_v1_december_1}{Pika-V1}%
	\TSNEsubfig{EvalCrafter}{show_1}{Show-1}%
	
	\par\smallskip
	\TSNEsubfig{EvalCrafter}{videocrafter-v1}{VideoCrafter}%
	\TSNEsubfig{EvalCrafter}{zeroscope}{ZeroScope}%
	
	\caption{t-SNE visualization of MOTSR representations across 14 generator subsets of EvalCrafter. Blue circles represent real videos, while orange triangles represent AI-generated videos.}
	\label{fig:tsne_evalcrafter}
\end{figure*}

\begin{figure*}[p]
	\centering
	\TSNEsubfig{VideoPhy}{LaVIE}{LaVie}%
	\TSNEsubfig{VideoPhy}{OpenSora}{OpenSora}%
	\TSNEsubfig{VideoPhy}{cogvideox}{CogVideoX}%
	\TSNEsubfig{VideoPhy}{cogvideox-5B}{CogVideoX-5B}%
	
	\par\smallskip
	\TSNEsubfig{VideoPhy}{dream_machine}{Dream Machine}%
	\TSNEsubfig{VideoPhy}{gen2}{Gen2}%
	\TSNEsubfig{VideoPhy}{pika_video}{Pika}%
	\TSNEsubfig{VideoPhy}{svd}{SVD}%
	
	\par\smallskip
	\TSNEsubfig{VideoPhy}{vc2}{VideoCrafter2}%
	\TSNEsubfig{VideoPhy}{zeroscope}{ZeroScope}%
	
	\caption{t-SNE visualization of MOTSR representations across 10 generator subsets of VideoPhy. Blue circles and orange triangles indicate real and AI-generated videos, respectively.}
	\label{fig:tsne_videophy}
\end{figure*}

\begin{figure*}[p]
	\centering
	\TSNEsubfig{VidProM}{ms_videos}{ModelScope}%
	\TSNEsubfig{VidProM}{opensora_videos}{OpenSora}%
	\TSNEsubfig{VidProM}{pika_videos}{Pika}%
	\TSNEsubfig{VidProM}{st2v_videos}{ST2V}%
	
	\par\smallskip
	\TSNEsubfig{VidProM}{t2vz_videos}{T2VZ}%
	\TSNEsubfig{VidProM}{vc2_videos}{VideoCrafter2}%
	
	\caption{t-SNE visualization of MOTSR representations across six generator subsets of VidProM. Blue circles and orange triangles denote real and AI-generated videos, respectively.}
	\label{fig:tsne_vidprom}
\end{figure*}

\begin{figure*}[p]
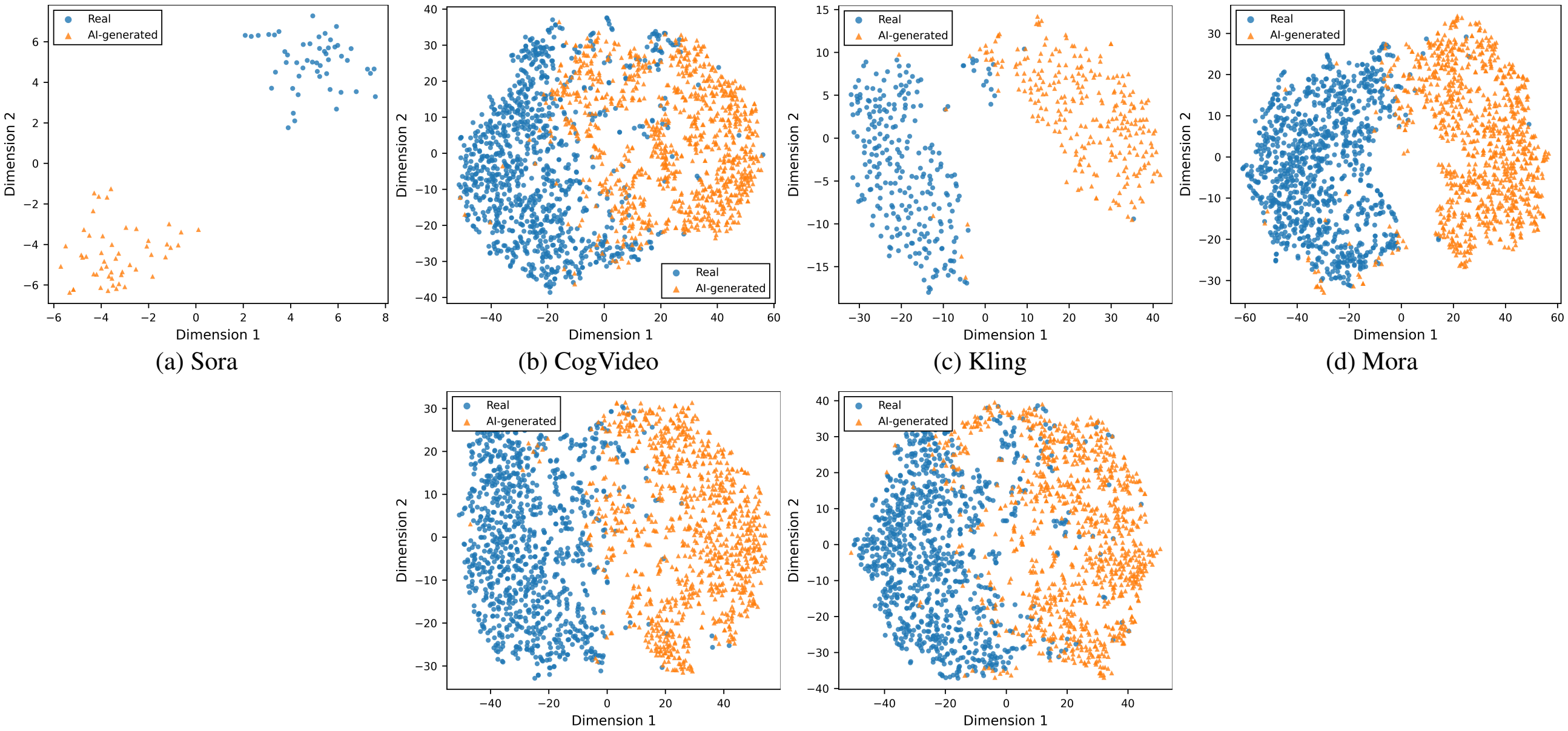

	\centering
	\TSNEsubfig{GenVidBench}{OpenAI_Sora}{Sora}%
	\TSNEsubfig{GenVidBench}{cogvideo}{CogVideo}%
	\TSNEsubfig{GenVidBench}{keling}{Kling}%
	\TSNEsubfig{GenVidBench}{mora}{Mora}%
	
	\par\smallskip
	\TSNEsubfig{GenVidBench}{musev}{MuseV}%
	\TSNEsubfig{GenVidBench}{svd}{SVD}%
	
	\caption{t-SNE visualization of MOTSR representations across six generator subsets of GenVidBench. Blue circles represent real videos, while orange triangles represent AI-generated videos.}
	\label{fig:tsne_genvidbench}
\end{figure*}

\end{document}